\documentclass[10pt,twocolumn,letterpaper]{article}

\usepackage[pagenumbers]{cvpr}
\usepackage{comment}
\usepackage{tabularx}

\usepackage{booktabs}
\usepackage{multirow}
\usepackage{graphicx}
\usepackage{colortbl}

\usepackage{multirow}
\usepackage{colortbl}

\definecolor{cvprblue}{rgb}{0.21,0.49,0.74}
\usepackage[pagebackref,breaklinks,colorlinks,allcolors=cvprblue]{hyperref}

\def\confName{}
\def\confYear{}

\title{Palm-JEPA: Structurally Anchored Joint-Embedding Predictive Architecture for Domain-Robust Palmprint Recognition}

\author{Seyed Jamal Seyedmohammadi\textsuperscript{1} \quad
Seyed Kawa Atapour\textsuperscript{2} \quad
Pai Chet Ng\textsuperscript{1} \quad
Zhixiang Chi\textsuperscript{3}\\
Bingjie Xu\textsuperscript{1} \quad
Arash Mohammadi\textsuperscript{2} \quad
Konstantinos N. Plataniotis\textsuperscript{3}\\[0.5em]
\textsuperscript{1}Singapore Institute of Technology \quad
\textsuperscript{2}Concordia University \quad
\textsuperscript{3}University of Toronto
}

\begin{document}

\maketitle
\begin{abstract}
Palmprint recognition systems must stay reliable when images come from new sensors and acquisition conditions, yet self-supervised methods designed for natural images neither emphasize the line structure that carries palmprint identity nor account for such domain shifts. We present Palm-JEPA, which extends the Joint-Embedding Predictive Architecture (I-JEPA) with two complementary pre-training components. \emph{Structural Anchoring} adds an auxiliary objective that predicts Gabor-based line descriptors of the hidden target patches with a contrastive loss, steering the representation toward the principal lines, wrinkles and creases that define identity. \emph{Synthetic Domain Perturbation} applies photometric corruptions only to the context view, so that clean target representations must be predicted across a simulated acquisition shift. Both components act only during pre-training and add no inference cost. Under cross-domain and cross-dataset evaluations on X-Palm and XJTU-UP, Palm-JEPA outperforms five self-supervised baselines in nearly all settings. Across the cross-domain protocols, it improves Rank-1 accuracy by $0.95$--$23.15$ percentage points and reduces the EER by up to $10.75$ points over the strongest baseline. On unseen datasets with a lightweight adapter, it improves Rank-1 accuracy by $19.08$--$23.32$ points and reduces the EER by $4.80$--$7.70$ points.
\end{abstract}
\section{Introduction}
\label{sec:intro}

\begin{figure}[t]
    \centering
    \includegraphics[width=\linewidth]{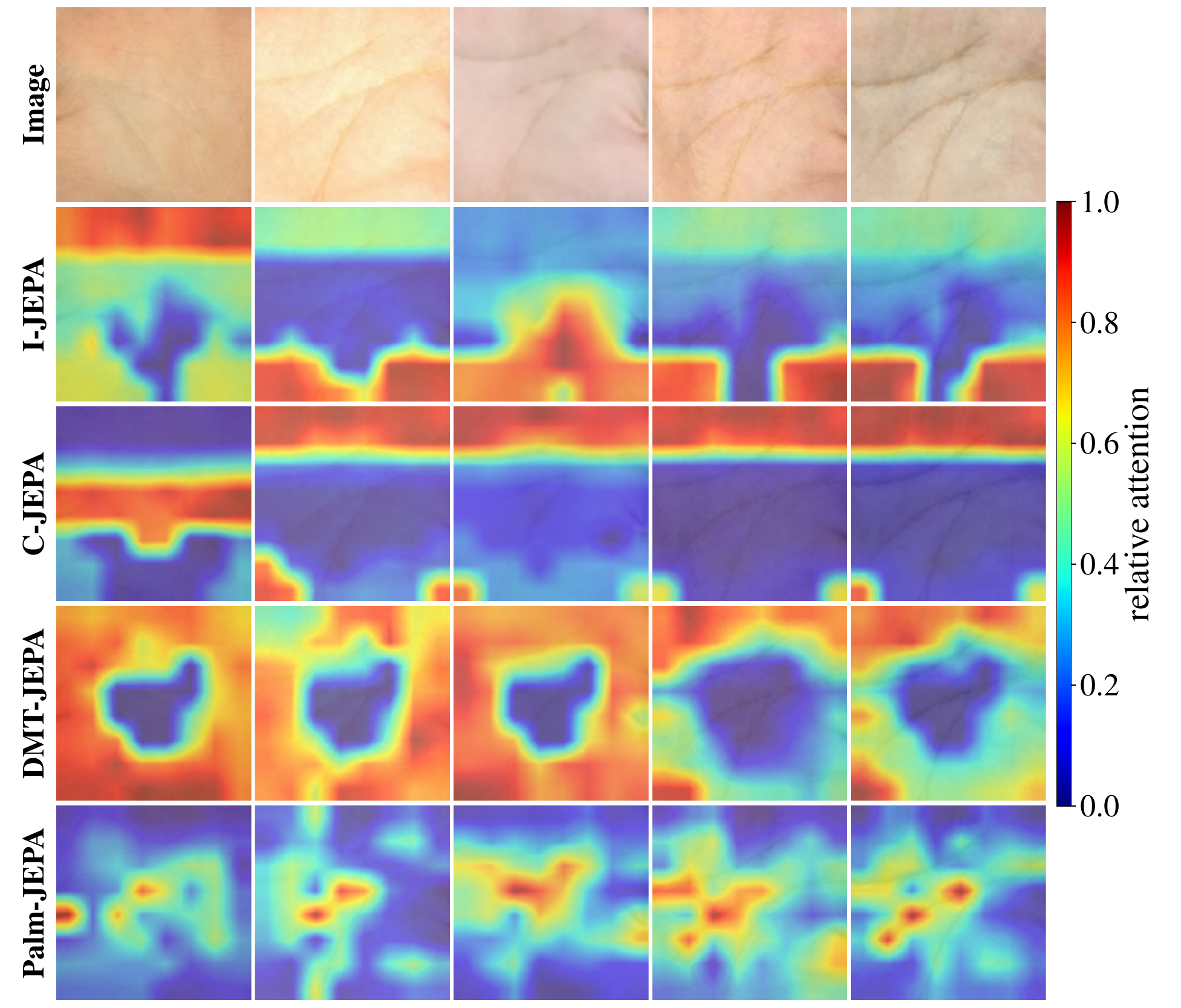}
    \caption{Last-layer attention maps of encoders trained with different methods on palmprint ROIs. The first row shows five example palmprint images, and the remaining rows show the attention of JEPA, C-JEPA, DMT-JEPA, and Palm-JEPA. JEPA and C-JEPA attend mainly to horizontal bands along the image borders, largely ignoring the palm interior. DMT-JEPA attends to the outer regions and leaves a compact region at the center with low attention, again without following the line structure. Palm-JEPA instead concentrates its attention on the principal lines and their intersections, which carry the identity-specific information.}
    \label{fig:am}
\end{figure}

Palmprint recognition depends on representations that capture identity while ignoring factors that carry no biometric information~\cite{bengio2013representation,achille2018emergence}. In a palmprint, identity is carried by the principal lines, wrinkles and creases, whereas real deployments change the sensor, the illumination and the acquisition setting, and with them the image appearance~\cite{ungureanu2020toward}. Labeled data from every new sensor is rarely available, which makes Self-Supervised Learning (SSL) on unlabeled palm images an attractive route to recognition systems that transfer across devices.

\begin{figure}[t]
    \centering
    \begin{subfigure}[t]{0.327\columnwidth}
        \centering
        \includegraphics[width=\linewidth]{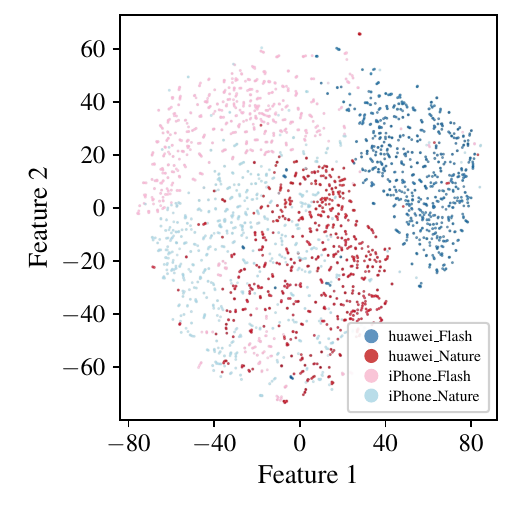}
        \caption{t-SNE.}
        \label{fig:tsne}
    \end{subfigure}\hfill
    \begin{subfigure}[t]{0.327\columnwidth}
        \centering
        \includegraphics[width=\linewidth]{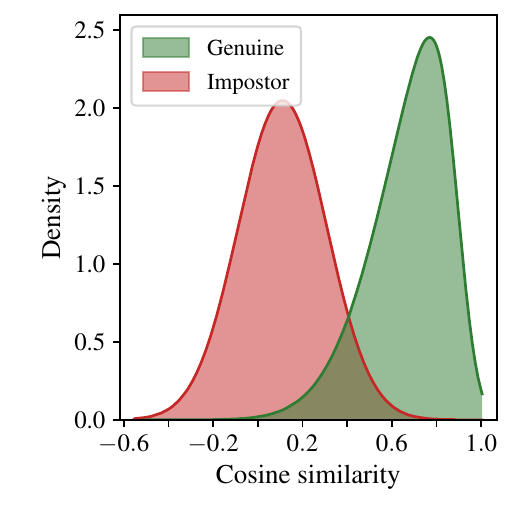}
        \caption{Seen (iPhone).}
        \label{fig:seen}
    \end{subfigure}\hfill
    \begin{subfigure}[t]{0.327\columnwidth}
        \centering
        \includegraphics[width=\linewidth]{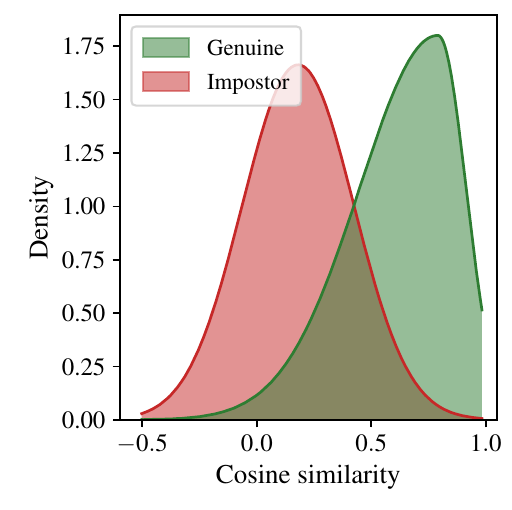}
        \caption{Unseen (Huawei).}
        \label{fig:unseen}
    \end{subfigure}
    \caption{Domain shift in the feature space. (a)~t-SNE of embeddings on the four XJTU-UP subsets (Huawei/iPhone, flash/natural light): samples cluster by capture condition regardless of identity. (b,c)~Cosine-similarity distributions of genuine and impostor pairs in a seen (b) and an unseen (c) domain: the overlap grows under domain shift.}
    \label{fig:domain_shift}
\end{figure}

Among SSL methods, the Joint-Embedding Predictive Architecture (I-JEPA)~\cite{JEPA} has shown strong performance on natural-image understanding. Rather than reconstructing pixels, it predicts the latent representations of masked target regions from a visible context, which encourages the model to capture higher-level structure instead of low-level detail. However, existing JEPA-based methods are developed and evaluated on object-centric datasets, where the goal is semantic understanding rather than identity discrimination. Their representations are therefore not designed to preserve the subtle structural differences between visually similar samples on which biometric recognition depends. In palmprints, these differences are carried by the principal lines, wrinkles and creases, which are stable geometric structures. As Fig.~\ref{fig:am} shows, encoders trained with existing methods do not focus on these patterns and instead attend to image borders or diffuse regions.

Furthermore, the robustness of the representations learned by existing methods under realistic deployment conditions remains an open challenge. In real-world deployments, palm images are acquired using different sensors, illumination settings, and acquisition conditions. These factors introduce substantial variations in image appearance that are unrelated to identity, leading to distribution mismatches between training and deployment data. As illustrated in Fig.~\ref{fig:domain_shift}(a), noticeable domain gaps exist among different subsets of the XJTU-UP~\cite{xjtu} dataset, resulting in distinct feature distributions across domains regardless of identity. Such discrepancies can significantly degrade recognition performance when models are evaluated under unseen acquisition conditions. As shown in Fig.~\ref{fig:domain_shift}(b-c), the distributions of genuine and impostor similarity scores exhibit substantially greater overlap in the unseen domain than in the training domain, despite the identities remaining fixed in both settings.

To address these limitations, we introduce two complementary palmprint-specific modifications to the I-JEPA framework. First, we incorporate structural anchoring into the representation learning process. Palmprints exhibit stable geometric structures, including principal lines, creases, and ridge patterns, that are largely invariant to sensor characteristics and environmental conditions. We leverage these structures as an inductive bias that guides the encoder toward identity-relevant features and away from superficial appearance cues. As illustrated in the last row of Fig.~\ref{fig:am}, this results in attention maps that focus more strongly on discriminative palm structures. 
Second, we explicitly improve robustness to domain shift by making the latent prediction task more challenging. Specifically, we introduce palm-specific corruptions into the context pathway, simulating appearance variations caused by real-world acquisition changes. The predictor must therefore infer the target representation from degraded contextual information, forcing the model to rely on stable structural cues instead of domain-specific appearance artifacts. Together, these two components transform I-JEPA from a general-purpose semantic representation learner into a palmprint-specific representation learning framework that is both identity-aware and domain-robust.

Our contributions are as follows. \textbf{C1:} \emph{Structural Anchoring}, an auxiliary objective that predicts Gabor-based descriptors of the hidden target patches with a contrastive loss, steering the representation toward identity-bearing line geometry. \textbf{C2:} \emph{Synthetic Domain Perturbation}, a context-only corruption strategy that makes the prediction task robust to sensor, illumination, and surface condition changes. \textbf{C3:} An evaluation against five self-supervised baselines on X-Palm and XJTU-UP under cross-domain and cross-dataset protocols, where Palm-JEPA gives the best results in nearly all settings. Over the strongest baseline, it improves Rank-1 accuracy by up to $23.15$ points and reduces the EER by up to $10.75$ points in cross-domain evaluations, and by up to $23.32$ and $7.70$ points in cross-dataset evaluations, without any additional inference cost over I-JEPA.
\section{Related Work}
\label{sec:RW}

\subsection{Representation Learning in Computer Vision}
Representation learning methods can be grouped by their supervision and learning objective. Generative self-supervised methods, such as VAEs~\cite{VAE} and masked image modeling (MAE~\cite{MAE}, MaskFeat~\cite{MaskFeat}), learn from unlabeled data by reconstructing the input or its masked parts, but their reconstruction objective is not aligned with identity discrimination.

Joint Embedding Architectures (JEAs) instead align the embeddings of different views of the same image. Contrastive methods such as SimCLR~\cite{SimCLR} and MoCo~\cite{MoCo} also repel other samples, which makes them dependent on large batches, memory banks or careful negative sampling. Negative-free methods avoid this and prevent collapse through architectural asymmetry (BYOL~\cite{BYOL}, SimSiam~\cite{SimSiam}), feature decorrelation and variance regularization (Barlow Twins~\cite{BarlowTwins}, VICReg~\cite{VICReg}), or self-distillation: DINO~\cite{DINO} trains a student to match a momentum teacher's centered and sharpened outputs across global and local crops, and DINOv2~\cite{DINOv2} adds masked-patch prediction and scales training to large curated data, yielding strong general-purpose features. 

Joint Embedding Predictive Architectures (JEPAs) replace view alignment with prediction: I-JEPA~\cite{JEPA} predicts the embeddings of masked target blocks from a context block, learning abstract features without pixel reconstruction or augmentations. Follow-up work addresses its weaknesses: C-JEPA~\cite{C-JEPA} adds a VICReg-style regularizer to prevent predictor collapse, LeJEPA~\cite{LeJEPA} replaces teacher-student heuristics with an isotropic-Gaussian regularizer (SIGReg), and DMT-JEPA~\cite{DMT-JEPA} strengthens local semantics by aggregating semantically similar neighboring patches into its targets. None of these JEPA methods, however, encodes the line structure that carries palmprint identity or explicitly addresses domain shift.

\subsection{Palmprint Recognition}
Early palmprint recognition treated the palm as a texture and encoded it with hand-crafted Gabor filters: Kong et al.~\cite{KongGabor2003} extracted texture features with 2-D Gabor filters and matched them by Hamming distance, and the Competitive Code~\cite{KongCompCode2004} keeps the orientation of the Gabor filter with the strongest response, which captures the dominant line orientation. Gabor-based orientation coding remained the reference representation for years, and it has been carried into deep networks: PalmNet~\cite{PalmNet} combines Gabor filters with PCA-learned convolutional filters, and CompNet~\cite{CompNet} and its successors, including CCNet~\cite{CCNet} and SAC-Net~\cite{SACNet}, use learnable Gabor kernels with competition mechanisms over orientation and scale. 
Self-supervised pre-training is less explored: SSLAUL~\cite{SSLAUL} pre-trains with a context-prediction pretext task on unlabeled palmprints and then fine-tunes with an uncertainty-weighted combination of losses and attention modules, so most of its contribution lies in the supervised stage, and it does not address cross-dataset domain shift.

\subsection{JEPA in Biometrics and Human Analysis}
Beyond generic images, JEPA-style latent prediction has recently been applied to human-centric data. V-JEPA~\cite{VJEPA} extends feature prediction to video, and a frozen V-JEPA encoder with attentive probes reaches strong results in facial expression recognition~\cite{VJEPAFER}. MeFEm~\cite{MeFEm} adapts JEPA to face images with face-focused masking for biometric and medical analysis. S-JEPA~\cite{SJEPA} predicts the latent representations of missing joints for skeletal action recognition, GaitJEPA~\cite{GaitJEPA} applies the idea to gait silhouettes and improves low-label identification, and Human-JEPA~\cite{HumanJEPA} adapts V-JEPA for perceiving and anticipating people. None of these addresses palmprints, and they do not tackle the domain shift that dominates palmprint deployment.

\begin{figure*}[t]
    \centering
    \includegraphics[width=0.9\textwidth]{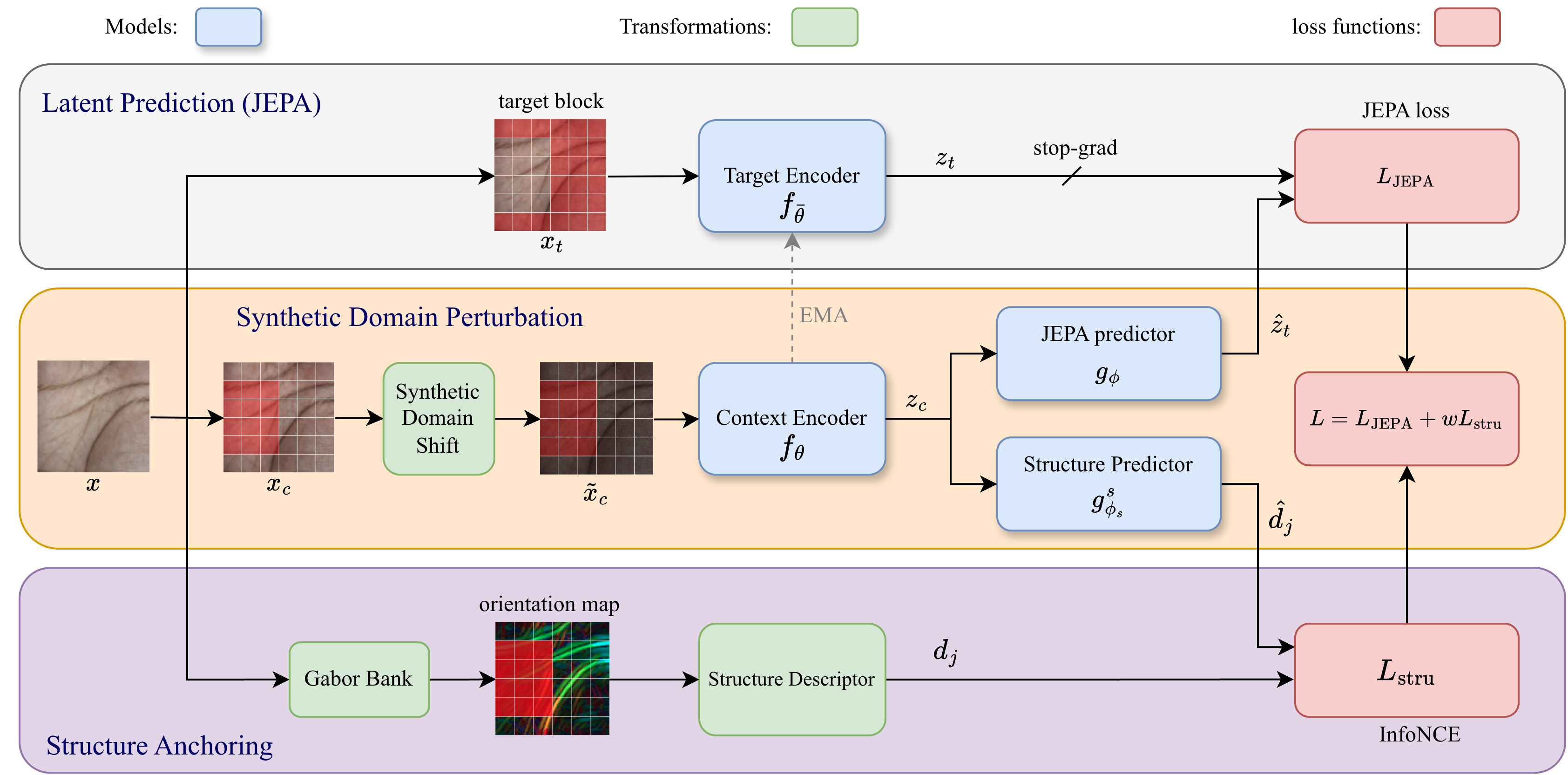}
    \caption{\textbf{Overview of Palm-JEPA.} Palm-JEPA extends I-JEPA with two complementary components. In the latent prediction branch (top), the target encoder $f_{\bar{\theta}}$ embeds the clean target block $x_t$ to produce the latent target $z_t$, while the context encoder $f_{\theta}$ processes a corrupted context view $\tilde{x}_c$ generated through Synthetic Domain Perturbation. The JEPA predictor $g_{\phi}$ predicts the target representation from the context representation $z_c$ and is optimized with $\mathcal{L}_{\mathrm{JEPA}}$. In parallel, Structural Anchoring extracts a Gabor-based descriptor $d_j$ from the target block and trains a structure predictor $g_{\phi_s}^{s}$ to predict the corresponding descriptor $\hat d_j$ from the same context representation. The resulting structure loss $\mathcal{L}_{\mathrm{stru}}$ encourages the learned representation to capture identity-bearing palm line patterns. The final training objective combines both losses: $\mathcal{L}=\mathcal{L}_{\mathrm{JEPA}}+\omega\mathcal{L}_{\mathrm{stru}}$.}
    \label{fig:architecture}
\end{figure*}

\section{Preliminaries}
\label{sec:prelim}

\subsection{I-JEPA}
Given an input image $x$, I-JEPA first partitions the image into a set of $N$ non-overlapping patches $\{x_j\}_{j=1}^{N}$, indexed by $j$. %
During training, a target block $x_t=\{x_j\}_{j\in B_i}$, consisting of a contiguous subset of neighboring patches with index set $B_i$, is sampled from the image; in practice $M$ such blocks $B_1,\dots,B_M$ are sampled. %
A larger contiguous region is then selected and the target block is removed to form the context image $x_c=\{x_j\}_{j\in B_c}$, such that $x_c \cap x_t = \emptyset$ (i.e., $B_c\cap B_i=\emptyset$). %
The context image is processed by a context encoder $f_{\theta}$, while the target block is processed by a target encoder $f_{\bar{\theta}}$, producing latent representations
\begin{equation}
z_c = f_{\theta}(x_c), \qquad 
z_t = f_{\bar{\theta}}(x_t), 
\end{equation}
where $\bar{\theta}$ denotes the parameters of the target encoder, and $\theta$ denotes the parameters of the context encoder, and $z_t=\{z_j\}_{j\in B_i}$ collects the embeddings $z_j$ of the target patches. %
Given the context representation $z_c$, a predictor network $g_{\phi}$ is trained to predict the target representation, $\hat{z}_t = g_{\phi}(z_c)$, where $\hat z_t=\{\hat z_j\}_{j\in B_i}$ and the predictor is queried with the positions of $B_i$, written $g_\phi(z_c,B_i)$. %
The target encoder is not updated through back-propagation. Instead, its parameters are updated as an Exponential Moving Average (EMA) of the context encoder parameters $\bar{\theta} \leftarrow m\bar{\theta} + (1-m)\theta,$ where $m$ is the momentum coefficient. The training objective minimizes the discrepancy between the predicted and target representations in the latent space:
\begin{equation} 
\mathcal{L}_{\mathrm{JEPA}} = \left\| \hat{z}_t - \operatorname{sg}(z_t) \right\|_2^2, 
\label{eq:jepa_loss}
\end{equation}
where $\operatorname{sg}(\cdot)$ denotes the stop-gradient operator. By predicting representations directly in the latent space rather than reconstructing pixels, I-JEPA encourages the learning of high-level semantic representations.

\subsection{Gabor Filter Bank} 
A Gabor filter is a sinusoidal wave windowed by a Gaussian. It acts as a band-pass filter: its response is large where the image locally contains a ridge or line with a particular orientation and width, and small elsewhere. A fixed bank of Gabor filters with $O$ orientations $\alpha_o=o\pi/O$ and $S$ scales $(\sigma_s,\kappa_s)$, where $\sigma_s$ is the envelope width and $\kappa_s$ the wavelength, is defined as:
\begin{equation}
    \psi_{o,s}(u,v)=\exp\!\Big(-\frac{u'^2+\gamma^2v'^2}{2\sigma_s^2}\Big)\cos\!\Big(\frac{2\pi u'}{\kappa_s}\Big),
    \label{eq:gabor}
\end{equation}
with $u'=u\cos\alpha_o+v\sin\alpha_o$, $v'=-u\sin\alpha_o+v\cos\alpha_o$ and aspect ratio $\gamma$. 

\section{Methodology}
\label{sec:method}

Self-supervised methods developed for natural images are rarely evaluated on palmprints, and their robustness to acquisition changes is largely unexplored. I-JEPA~\cite{JEPA} predicts representations of masked regions in latent space instead of reconstructing pixels, and therefore avoids modeling low-level appearance. However, it has no mechanism to effectively extract identity-bearing representations, and the context and target views of I-JEPA come from the same image and share its photometric statistics (illumination, colour response, sensor noise, palm surface condition). The prediction task can then be solved partly through appearance cues of the training domain rather than through identity-bearing line structure, which limits transfer to unseen sensors and acquisition settings.

To resolve the challenges mentioned above, we propose \textbf{Palm-JEPA}, which extends I-JEPA with two complementary components (as illustrated in Fig.~\ref{fig:architecture}): (i) \emph{Structural Anchoring}, an auxiliary objective in which the model also infers line descriptors of the hidden patches, steering the representation towards the line geometry that defines palmprint identity. This component modifies the JEPA architecture and makes it palmprint-specific; and (ii) \emph{Synthetic Domain Perturbation}, which perturbs only the image patches seen by the context branch, so that the clean target representation must be predicted across a simulated domain shift. This component tries to address domain shift issue and learn more robust representations. Both components act only during pretraining and add no cost at inference.

\subsection{Structural Anchoring}
\label{sec:anchor}

Principal lines, wrinkles and creases carry the identity information of a palmprint, but I-JEPA has no explicit mechanism to encourage its latent space to encode such structures. We therefore introduce Structural Anchoring, an auxiliary objective that requires the model to predict a structural descriptor of the hidden target patches. To construct this descriptor, we employ a bank of Gabor filters, which have long been used in palmprint recognition because of their ability to capture oriented line patterns~\cite{KongCompCode2004,gabor1}. By predicting Gabor-based descriptors rather than raw pixels, the model is encouraged to focus on stable line geometry that is both identity-discriminative and relatively invariant to acquisition conditions.

\noindent\textbf{Gabor line descriptors.} Palm principal lines and wrinkles are dark ridges, so a bank of Gabor filters $\psi_{o,s}$, with $O$ orientations $o$ and $S$ scales $s$ (kernel widths), measures how much line-like structure of each orientation and width is present around every pixel. Each kernel is shifted to zero mean, making it insensitive to uniform brightness, and scaled to unit $\ell_2$ norm, making responses comparable across scales. For patch $j$ with pixel region $\Omega_j$, the descriptor is the normalised mean response magnitude of the clean image $x$,
\begin{align}
    \bar r_j &= \Big[\frac{1}{|\Omega_j|}\sum_{(u,v)\in\Omega_j}\big|(x^{(c)}*\psi_{o,s})(u,v)\big|\Big]_{c,o,s}\in\mathbb{R}^{D_g}, \label{eq:energy}\\
    d_j &= \frac{\bar r_j}{\|\bar r_j\|_2}, \label{eq:desc}
\end{align}
where $x^{(c)}$ is colour channel $c$ of the $C$ channels, $o\in\{0,\dots,O-1\}$ indexes $O$ evenly spaced orientations, $s\in\{0,\dots,S-1\}$ indexes $S$ scales, and $D_g=C\,O\,S$. The descriptors are computed without gradients, and the targets of target block $B_i$ are $\{d_j\}_{j\in B_i}$.

\begin{figure}[t]
    \centering
    \includegraphics[width=\columnwidth]{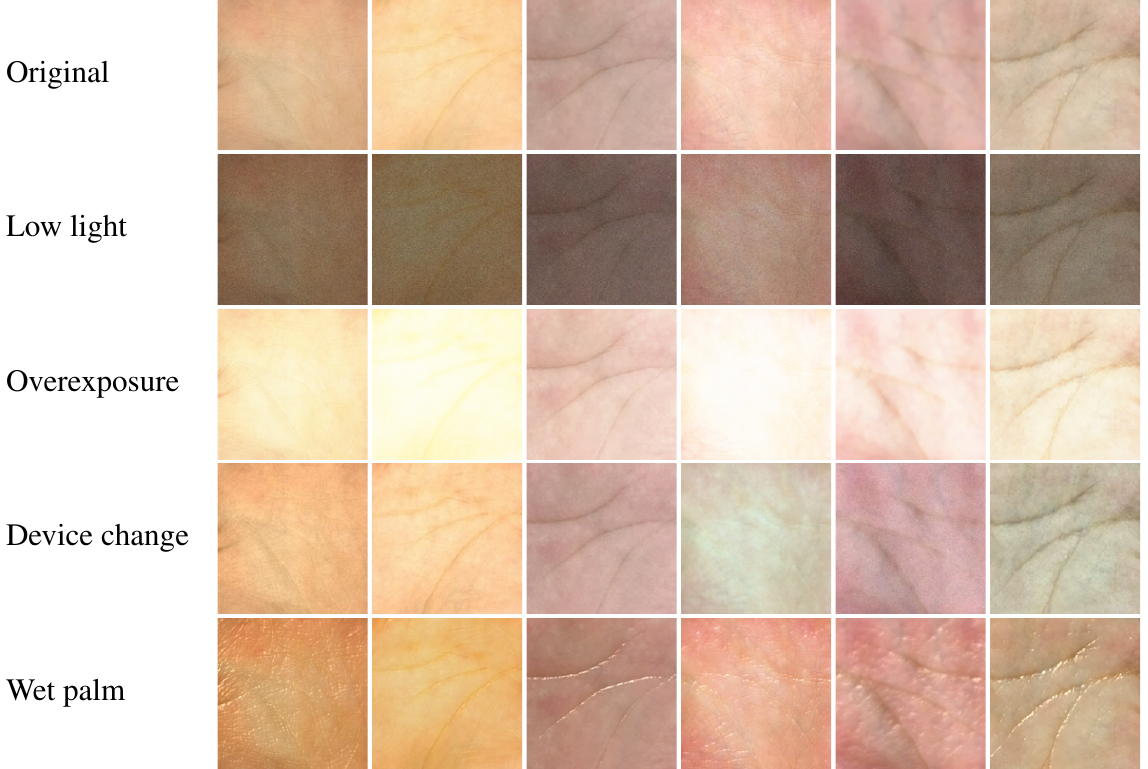}
    \caption{Simulated domain shifts. The top row shows original palm images. The remaining rows illustrate examples of the three perturbation categories: lighting changes (low light and overexposure), device changes, and surface changes (wet palm).}
    \label{figures/domain_shifts}
\end{figure}

\noindent\textbf{What the descriptor preserves.} Averaging response magnitudes over a patch summarises its orientation- and scale-dependent texture energy: $d_j$ tells which line orientations and widths dominate the patch, and the normalisation removes the overall contrast. It is a compact, illumination-robust summary of local line structure. The finer spatial arrangement is left to the latent-prediction branch.

\noindent\textbf{Structure prediction.} A second predictor $g^{\mathrm{s}}_{\phi_{\mathrm{s}}}$, with the same architecture as the appearance predictor $g_\phi$ of Sec.~\ref{sec:prelim} but independent weights, is attached to the context encoder. Both receive the same context tokens $z_c$ and query the same target positions through mask tokens that carry their positional embeddings. The appearance predictor returns $\{\hat z_j\}_{j\in B_i}=g_\phi(z_c,B_i)$ for Eq.~\eqref{eq:jepa_loss}; the structure predictor returns $\{\tilde z_j\}_{j\in B_i}=g^{\mathrm{s}}_{\phi_{\mathrm{s}}}(z_c,B_i)$, which a small MLP head $h_\omega$ maps to descriptor space, $\hat d_j=h_\omega(\tilde z_j)\in\mathbb{R}^{D_g}$.

\begin{table*}[t]
\centering
\footnotesize
\setlength{\tabcolsep}{8pt}          %
\renewcommand{\arraystretch}{0.9}    %
\caption{Cross-domain results on XJTU-UP (EER and R1 in \%, mean $\pm$ std over 5 seeds). Each block is pre-trained on the listed subsets, and the remaining subsets are the unseen domains. IN/IF: iPhone under natural light/flash; HN/HF: Huawei under natural light/flash. \textbf{Bold}: best; \underline{underline}: second best.}
\label{tab:results_xjtu_stacked}
\resizebox{\textwidth}{!}{%
\begin{tabular}{ll|cc|cc|cc}
\toprule
\multirow{2}{*}{Pre-train} & \multirow{2}{*}{Method}
 & \multicolumn{2}{c|}{\shortstack{Seen-Domain\\Unseen-ID}}
 & \multicolumn{2}{c|}{\shortstack{Unseen-Domain\\Seen-ID}}
 & \multicolumn{2}{c}{\shortstack{Unseen-Domain\\Unseen-ID}} \\
\cmidrule(lr){3-4} \cmidrule(lr){5-6} \cmidrule(lr){7-8}
 & & EER $\downarrow$ & R1 $\uparrow$ & EER $\downarrow$ & R1 $\uparrow$ & EER $\downarrow$ & R1 $\uparrow$ \\
\midrule
\multirow{6}{*}{IN}
 & VICReg~\cite{VICReg}        & $23.82\pm2.01$ & $61.30\pm3.58$ & $30.73\pm1.23$ & $65.95\pm3.54$ & $33.47\pm1.79$ & $71.12\pm3.11$ \\
 & MaskFeat~\cite{MaskFeat}    & $17.41\pm2.34$ & $75.01\pm1.91$ & $42.90\pm0.45$ & $59.81\pm0.71$ & $42.76\pm1.86$ & $66.79\pm0.38$ \\
 & I-JEPA~\cite{JEPA}          & $11.45\pm2.55$ & $84.13\pm5.17$ & $25.09\pm2.96$ & $73.54\pm4.61$ & $\underline{25.87\pm2.89}$ & $78.60\pm3.05$ \\
 & DMT-JEPA~\cite{DMT-JEPA}    & $\underline{9.63\pm0.52}$ & $\underline{90.45\pm1.33}$ & $27.01\pm1.71$ & $\underline{78.23\pm1.04}$ & $26.55\pm2.30$ & $\underline{82.75\pm0.97}$ \\
 & C-JEPA~\cite{C-JEPA}        & $10.19\pm1.76$ & $85.83\pm3.97$ & $\underline{24.66\pm1.85}$ & $75.75\pm2.28$ & $26.24\pm2.36$ & $79.45\pm2.37$ \\
 \rowcolor{gray!15}
 & Palm-JEPA                   & $\mathbf{7.12\pm1.11}$ & $\mathbf{94.73\pm2.09}$ & $\mathbf{13.97\pm1.21}$ & $\mathbf{91.42\pm1.11}$ & $\mathbf{17.98\pm1.57}$ & $\mathbf{90.99\pm1.74}$ \\
\midrule
\multirow{6}{*}{IN+IF}
 & VICReg~\cite{VICReg}        & $36.37\pm1.66$ & $63.38\pm2.12$ & $37.00\pm0.45$ & $52.08\pm2.49$ & $37.08\pm2.07$ & $60.78\pm2.04$ \\
 & MaskFeat~\cite{MaskFeat}    & $22.52\pm1.68$ & $80.44\pm3.80$ & $45.79\pm0.23$ & $56.55\pm1.70$ & $45.66\pm1.26$ & $62.92\pm3.46$ \\
 & I-JEPA~\cite{JEPA}          & $20.98\pm3.68$ & $76.50\pm3.74$ & $20.16\pm2.95$ & $66.50\pm5.24$ & $22.83\pm1.64$ & $73.39\pm4.34$ \\
 & DMT-JEPA~\cite{DMT-JEPA}    & $\underline{14.65\pm1.05}$ & $\underline{88.56\pm1.73}$ & $\underline{19.77\pm1.21}$ & $\underline{78.39\pm4.08}$ & $\underline{22.74\pm2.53}$ & $\underline{81.70\pm5.12}$ \\
 & C-JEPA~\cite{C-JEPA}        & $17.08\pm3.50$ & $82.46\pm4.22$ & $20.07\pm4.16$ & $71.55\pm6.88$ & $22.81\pm3.81$ & $76.02\pm3.61$ \\
 \rowcolor{gray!15}
 & Palm-JEPA                   & $\mathbf{10.47\pm0.96}$ & $\mathbf{93.92\pm1.68}$ & $\mathbf{10.13\pm0.71}$ & $\mathbf{92.76\pm0.44}$ & $\mathbf{18.91\pm1.58}$ & $\mathbf{87.70\pm1.45}$ \\
\midrule
\multirow{6}{*}{HN+HF}
 & VICReg~\cite{VICReg}        & $36.76\pm1.20$ & $61.16\pm3.68$ & $35.03\pm1.07$ & $56.30\pm0.70$ & $35.57\pm1.60$ & $63.51\pm2.68$ \\
 & MaskFeat~\cite{MaskFeat}    & $35.56\pm2.89$ & $\underline{66.82\pm2.48}$ & $22.28\pm2.10$ & $\underline{72.29\pm0.85}$ & $22.98\pm1.42$ & $\underline{77.37\pm3.19}$ \\
 & I-JEPA~\cite{JEPA}          & $31.09\pm6.36$ & $54.34\pm10.29$ & $25.44\pm4.80$ & $55.79\pm9.00$ & $26.82\pm4.33$ & $64.27\pm9.11$ \\
 & DMT-JEPA~\cite{DMT-JEPA}    & $31.13\pm2.57$ & $63.12\pm3.24$ & $21.20\pm1.84$ & $68.09\pm2.78$ & $\underline{22.66\pm2.12}$ & $68.44\pm3.36$ \\
 & C-JEPA~\cite{C-JEPA}        & $\underline{26.87\pm6.18}$ & $64.68\pm10.76$ & $\underline{19.84\pm4.21}$ & $68.69\pm11.53$ & $22.86\pm4.26$ & $72.45\pm10.63$ \\
 \rowcolor{gray!15}
 & Palm-JEPA                   & $\mathbf{20.37\pm2.46}$ & $\mathbf{87.10\pm2.32}$ & $\mathbf{9.09\pm0.31}$ & $\mathbf{95.44\pm0.78}$ & $\mathbf{14.24\pm1.58}$ & $\mathbf{93.46\pm1.90}$ \\
\bottomrule
\end{tabular}%
}
\end{table*}

\begin{table*}[t]
\centering
\footnotesize
\setlength{\tabcolsep}{8pt}          %
\renewcommand{\arraystretch}{0.9}    %
\caption{Cross-domain results on X-Palm (EER and R1 in \%, mean $\pm$ std over 5 seeds). Top: spectral split, pre-trained on S1 = \{sf, close, jf, fl, bf, rnd\}. Middle and bottom: device split, pre-trained on iPhone and tested on other brands, and vice versa; Unseen-Domain Seen-ID is undefined here because each subject uses a single phone brand. \textbf{Bold}: best; \underline{underline}: second best.}
\label{tab:results_xpalm_three_settings}
\resizebox{\textwidth}{!}{%
\begin{tabular}{ll|cc|cc|cc}
\toprule
\multirow{2}{*}{Pre-train} & \multirow{2}{*}{Method}
 & \multicolumn{2}{c|}{\shortstack{Seen-Domain\\Unseen-ID}}
 & \multicolumn{2}{c|}{\shortstack{Unseen-Domain\\Seen-ID}}
 & \multicolumn{2}{c}{\shortstack{Unseen-Domain\\Unseen-ID}} \\
\cmidrule(lr){3-4} \cmidrule(lr){5-6} \cmidrule(lr){7-8}
 & & EER $\downarrow$ & R1 $\uparrow$ & EER $\downarrow$ & R1 $\uparrow$ & EER $\downarrow$ & R1 $\uparrow$ \\
\midrule
\multirow{6}{*}{S1}
 & VICReg~\cite{VICReg}        & $40.96\pm1.39$ & $21.17\pm3.82$ & $41.90\pm0.94$ & $8.84\pm1.15$ & $43.89\pm1.91$ & $12.09\pm2.83$ \\
 & MaskFeat~\cite{MaskFeat}    & $29.59\pm1.04$ & $41.81\pm2.44$ & $32.46\pm1.36$ & $14.07\pm1.60$ & $33.82\pm3.25$ & $22.69\pm5.13$ \\
 & I-JEPA~\cite{JEPA}          & $26.06\pm1.80$ & $51.17\pm3.07$ & $\underline{31.59\pm1.80}$ & $20.42\pm1.43$ & $33.55\pm2.30$ & $28.41\pm3.09$ \\
 & DMT-JEPA~\cite{DMT-JEPA}    & $26.54\pm0.55$ & $53.22\pm4.77$ & $32.36\pm1.45$ & $20.98\pm1.22$ & $33.41\pm1.22$ & $29.87\pm5.46$ \\
 & C-JEPA~\cite{C-JEPA}        & $\underline{25.54\pm1.07}$ & $\underline{53.89\pm4.00}$ & $31.62\pm1.47$ & $\underline{21.25\pm1.56}$ & $\underline{32.93\pm1.34}$ & $\underline{30.62\pm4.77}$ \\
 \rowcolor{gray!15}
 & Palm-JEPA                   & $\mathbf{23.29\pm1.65}$ & $\mathbf{56.17\pm4.45}$ & $\mathbf{28.73\pm1.22}$ & $\mathbf{24.58\pm2.24}$ & $\mathbf{31.76\pm2.19}$ & $\mathbf{31.57\pm5.44}$ \\
\midrule
\multirow{6}{*}{iPhone}
 & VICReg~\cite{VICReg}        & $45.64\pm1.81$ & $19.56\pm4.98$ & -- & -- & $39.72\pm0.16$ & $10.73\pm0.30$ \\
 & MaskFeat~\cite{MaskFeat}    & $\underline{33.33\pm2.00}$ & $40.12\pm6.82$ & -- & -- & $26.05\pm0.29$ & $31.55\pm1.27$ \\
 & I-JEPA~\cite{JEPA}          & $34.11\pm2.13$ & $\underline{47.35\pm9.14}$ & -- & -- & $\underline{24.74\pm0.88}$ & $\underline{47.58\pm1.95}$ \\
 & DMT-JEPA~\cite{DMT-JEPA}    & $36.21\pm2.57$ & $44.22\pm7.37$ & -- & -- & $27.47\pm1.31$ & $41.81\pm3.62$ \\
 & C-JEPA~\cite{C-JEPA}        & $34.19\pm2.64$ & $46.34\pm8.71$ & -- & -- & $25.11\pm0.77$ & $46.51\pm2.08$ \\
 \rowcolor{gray!15}
 & Palm-JEPA                   & $\mathbf{32.09\pm2.52}$ & $\mathbf{55.91\pm6.57}$ & -- & -- & $\mathbf{21.34\pm0.40}$ & $\mathbf{56.07\pm1.54}$ \\
\midrule
\multirow{6}{*}{\shortstack{Other\\Brands}}
 & VICReg~\cite{VICReg}        & $38.25\pm2.05$ & $26.21\pm4.42$ & -- & -- & $44.62\pm0.21$ & $8.07\pm1.45$ \\
 & MaskFeat~\cite{MaskFeat}    & $26.09\pm1.97$ & $53.45\pm9.24$ & -- & -- & $35.43\pm1.29$ & $23.06\pm2.68$ \\
 & I-JEPA~\cite{JEPA}          & $23.71\pm2.31$ & $69.07\pm5.40$ & -- & -- & $\underline{33.44\pm0.70}$ & $31.26\pm2.17$ \\
 & DMT-JEPA~\cite{DMT-JEPA}    & $24.69\pm2.63$ & $68.30\pm8.54$ & -- & -- & $33.87\pm0.88$ & $\underline{31.97\pm1.27}$ \\
 & C-JEPA~\cite{C-JEPA}        & $\underline{23.12\pm2.47}$ & $\underline{70.24\pm6.33}$ & -- & -- & $\mathbf{32.92\pm0.68}$ & $31.63\pm2.14$ \\
 \rowcolor{gray!15}
 & Palm-JEPA                   & $\mathbf{20.17\pm1.98}$ & $\mathbf{80.29\pm3.41}$ & -- & -- & $\mathbf{32.92\pm0.87}$ & $\mathbf{35.06\pm1.37}$ \\
\bottomrule
\end{tabular}%
}
\end{table*}

\noindent\textbf{Structure loss.} Most palm patches contain only a few faint lines, so their descriptors are close to one another. A regression loss can then be reduced by predicting the same average pattern for every patch, without using the visible context. We therefore use a contrastive InfoNCE~\cite{oord2018cpc} objective: each prediction $\hat d_n$ must be closer to its own target $d_n$ than to the descriptors $d_m$ of the other target patches in the mini-batch. These $N_b$ patches come from all images and target blocks, so a generic prediction no longer lowers the loss and the model must predict patch-specific line structure:
\begin{equation}
    \mathcal{L}_{\mathrm{stru}}=-\frac{1}{N_b}\sum_{n=1}^{N_b}
    \log\frac{\exp\big(\cos(\hat d_n,d_n)/\tau\big)}{\sum_{m=1}^{N_b}\exp\big(\cos(\hat d_n,d_m)/\tau\big)},
    \label{eq:struct}
\end{equation}
where $\cos(\cdot,\cdot)$ is cosine similarity and $\tau$ is a temperature. The predictor sees only the visible patches of the \emph{perturbed} image, whereas the targets $d_j$ are computed from the \emph{clean} image at the \emph{hidden} patches. To minimise Eq.~\eqref{eq:struct}, the model must therefore (i) ignore the simulated domain shifts (Sec.~\ref{sec:perturb}), which alter the input but not the targets, and (ii) use the geometry of the visible lines, such as their orientation and continuity, to predict which line pattern lies in each hidden patch. The structural target thus anchors the representation to identity-bearing line geometry that is stable across acquisition conditions.

\subsection{Synthetic Domain Perturbation}
\label{sec:perturb}
Structural anchoring (Sec.~\ref{sec:anchor}) specifies \emph{what} the representation should encode: the oriented line structure that carries identity. It does not specify what the representation should \emph{ignore}. We therefore pair structural anchoring with a synthetic domain perturbation that exposes the encoder to such appearance changes during pretraining, so that it learns to extract the same line structure regardless of the domain.

\noindent\textbf{Domain-shift simulation.}
Palmprint datasets exhibit substantial variability in acquisition conditions, including imaging devices, illumination settings, and palm surface appearance. To improve robustness to such variations, we simulate domain shift during pretraining by applying photometric transformations to the context view. Specifically, we model three common sources of variation: \emph{lighting changes}, including low-light and overexposure conditions; \emph{device changes}, which affect color rendering, image sharpness, noise characteristics, and compression artifacts; and \emph{surface changes}, which alter the visual appearance of the palm due to factors such as moisture and specular reflections. During training, these perturbations are applied with randomly sampled strengths and combinations, exposing the model to a diverse range of acquisition conditions. Importantly, all transformations are purely photometric and preserve the underlying palm geometry. As a result, the patch layout and masking pattern remain identical between the original image and its perturbed counterpart, allowing the model to learn representations that are invariant to appearance changes while preserving identity-related structure. 

\noindent\textbf{Asymmetric prediction.} The corruption is applied only to the context branch, $z_c=f_\theta(\tilde x_c)$, while the targets in Eq.~\eqref{eq:jepa_loss} are computed from the clean image, $z_t=f_{\bar\theta}(x_t)$. The context encoder must map appearance variations of the same palm to the same clean latent, much like denoising objectives and asymmetric teacher--student training~\cite{BYOL}. Perturbing the targets as well would either let the predictor copy the shared photometric cues or add unpredictable nuisance noise to the targets. 

\subsection{Overall Objective and Inference.}
\label{sec:objective}
Palm-JEPA is trained end-to-end with
\begin{equation}
    \mathcal{L}=\mathcal{L}_{\mathrm{JEPA}}+\omega\,\mathcal{L}_{\mathrm{stru}},
    \label{eq:total}
\end{equation}
where $\omega$ balances the two terms. The target encoder $\bar\theta$ is updated only by EMA, and the Gabor bank is fixed. The corruptions, the Gabor bank, and both predictors are used only during pretraining. At test time the target encoder embeds the full image, its patch tokens are average-pooled and $\ell_2$-normalised, and identities are matched by cosine similarity, at exactly the inference cost of I-JEPA.

\begin{table*}[t]
\centering
\footnotesize
\setlength{\tabcolsep}{5pt}
\caption{Cross-dataset results with XJTU-UP held out (EER and R1 in \%, mean $\pm$ std over 3 seeds). Zero-shot uses the frozen encoder; the adapted settings train a linear adapter on it with 20\% of XJTU-UP, using either 20\% of the identities (tested on the rest) or 20\% of each identity's samples. \textbf{Bold}: best; \underline{underline}: second best.}
\label{tab:results_cross_dataset_xjtu}
\resizebox{\textwidth}{!}{%
\begin{tabular}{l|cc|cc|cc|cc}
\toprule
\multirow{3}{*}{Method} & \multicolumn{2}{c|}{\multirow{2}{*}{Seen datasets}} & \multicolumn{6}{c}{Unseen dataset (XJTU-UP)} \\
\cmidrule(lr){4-9}
 & \multicolumn{2}{c|}{} & \multicolumn{2}{c|}{Zero-shot} & \multicolumn{2}{c|}{Adapted, held-out IDs} & \multicolumn{2}{c}{Adapted, enrolled IDs} \\
\cmidrule(lr){2-3} \cmidrule(lr){4-5} \cmidrule(lr){6-7} \cmidrule(lr){8-9}
 & EER $\downarrow$ & R1 $\uparrow$ & EER $\downarrow$ & R1 $\uparrow$ & EER $\downarrow$ & R1 $\uparrow$ & EER $\downarrow$ & R1 $\uparrow$ \\
\midrule
VICReg~\cite{VICReg}     & $30.76\pm0.40$ & $20.71\pm0.43$ & $38.96\pm0.14$ & $51.94\pm0.53$ & $28.30\pm0.56$ & $56.35\pm1.15$ & $27.71\pm0.17$ & $50.56\pm0.28$ \\
MaskFeat~\cite{MaskFeat}   & $30.95\pm0.43$ & $\underline{41.99\pm0.63}$ & $30.87\pm0.51$ & $64.77\pm1.86$ & $17.58\pm0.41$ & $69.67\pm0.60$ & $16.16\pm0.16$ & $64.17\pm1.24$ \\
I-JEPA~\cite{JEPA}       & $28.87\pm0.85$ & $27.95\pm0.98$ & $21.46\pm0.95$ & $64.16\pm0.54$ & $\underline{16.15\pm0.18}$ & $66.85\pm1.52$ & $\underline{13.44\pm0.30}$ & $63.86\pm0.73$ \\
DMT-JEPA~\cite{DMT-JEPA}   & $29.13\pm2.35$ & $35.13\pm1.11$ & $\mathbf{19.62\pm1.62}$ & $\underline{74.75\pm2.28}$ & $16.91\pm0.63$ & $\underline{71.25\pm0.93}$ & $14.32\pm0.38$ & $\underline{70.42\pm0.13}$ \\
C-JEPA~\cite{C-JEPA}     & $\underline{26.05\pm2.62}$ & $25.89\pm6.86$ & $21.90\pm3.36$ & $58.57\pm11.34$ & $17.41\pm1.07$ & $70.39\pm0.87$ & $15.25\pm0.29$ & $68.05\pm0.22$ \\
\rowcolor{gray!15}
Palm-JEPA & $\mathbf{12.12\pm0.73}$ & $\mathbf{74.39\pm1.27}$ & $\underline{21.01\pm1.41}$ & $\mathbf{91.39\pm0.54}$ & $\mathbf{9.16\pm0.47}$ & $\mathbf{91.08\pm0.54}$ & $\mathbf{5.74\pm0.17}$ & $\mathbf{93.74\pm0.19}$ \\
\bottomrule
\end{tabular}%
}
\end{table*}

\begin{table*}[t]
\centering
\footnotesize
\setlength{\tabcolsep}{5pt}
\caption{Cross-dataset results with X-Palm held out (EER and R1 in \%, mean $\pm$ std over 3 runs). \textbf{Bold}: best; \underline{underline}: second best.}
\label{tab:results_cross_dataset_xpalm}
\resizebox{\textwidth}{!}{%
\begin{tabular}{l|cc|cc|cc|cc}
\toprule
\multirow{3}{*}{Method} & \multicolumn{2}{c|}{\multirow{2}{*}{Seen datasets}} & \multicolumn{6}{c}{Unseen dataset (X-Palm)} \\
\cmidrule(lr){4-9}
 & \multicolumn{2}{c|}{} & \multicolumn{2}{c|}{Zero-shot} & \multicolumn{2}{c|}{Adapted, held-out IDs} & \multicolumn{2}{c}{Adapted, enrolled IDs} \\
\cmidrule(lr){2-3} \cmidrule(lr){4-5} \cmidrule(lr){6-7} \cmidrule(lr){8-9}
 & EER $\downarrow$ & R1 $\uparrow$ & EER $\downarrow$ & R1 $\uparrow$ & EER $\downarrow$ & R1 $\uparrow$ & EER $\downarrow$ & R1 $\uparrow$ \\
\midrule
VICReg~\cite{VICReg}    & $26.86\pm0.46$ & $33.28\pm0.99$ & $45.38\pm0.10$ & $8.66\pm0.38$ & $39.56\pm0.67$ & $11.34\pm0.59$ & $40.63\pm0.27$ & $8.41\pm0.25$ \\
MaskFeat~\cite{MaskFeat}  & $23.70\pm0.70$ & $\underline{59.41\pm0.46}$ & $48.82\pm0.54$ & $\underline{16.73\pm0.85}$ & $\underline{30.50\pm0.74}$ & $\underline{18.70\pm0.64}$ & $32.58\pm0.70$ & $\underline{15.18\pm0.80}$ \\
I-JEPA~\cite{JEPA}      & $\underline{21.78\pm0.95}$ & $49.21\pm0.86$ & $\underline{42.65\pm0.65}$ & $8.42\pm0.53$ & $31.68\pm0.25$ & $9.11\pm0.21$ & $\underline{32.28\pm0.09}$ & $7.29\pm0.41$ \\
DMT-JEPA~\cite{DMT-JEPA}  & $24.18\pm1.98$ & $50.99\pm2.27$ & $45.03\pm1.24$ & $7.96\pm1.42$ & $31.86\pm0.57$ & $9.92\pm0.72$ & $35.22\pm0.36$ & $7.28\pm0.52$ \\
C-JEPA~\cite{C-JEPA}    & $23.13\pm2.56$ & $50.34\pm5.64$ & $\mathbf{42.45\pm1.71}$ & $9.56\pm2.49$ & $31.91\pm0.13$ & $10.12\pm0.45$ & $33.51\pm0.16$ & $7.56\pm0.55$ \\
\rowcolor{gray!15}
Palm-JEPA & $\mathbf{4.58\pm0.35}$ & $\mathbf{94.61\pm0.98}$ & $45.69\pm0.88$ & $\mathbf{25.19\pm1.14}$ & $\mathbf{25.64\pm0.61}$ & $\mathbf{37.78\pm0.55}$ & $\mathbf{27.48\pm0.43}$ & $\mathbf{35.82\pm0.39}$ \\
\bottomrule
\end{tabular}%
}
\end{table*}

\section{Experiments}

\subsection{Experiment Setup}
\textbf{Baselines.} We compare Palm-JEPA with five self-supervised baselines that cover the main families of representation learning discussed in Sec.~\ref{sec:RW}: VICReg~\cite{VICReg}, MaskFeat~\cite{MaskFeat}, I-JEPA~\cite{JEPA}, C-JEPA~\cite{C-JEPA} and DMT-JEPA~\cite{DMT-JEPA}. For a fair comparison, all baselines use the same backbone, are pre-trained on the same unlabeled palmprint data, and are evaluated under the same protocol as Palm-JEPA.

\noindent\textbf{Datasets.} We use public palmprint datasets covering different devices and conditions. X-Palm~\cite{xpalm} has over 6{,}000 images of 103 individuals (206 hands), from multispectral scanners and from smartphones of more than 80 device models. XJTU-UP~\cite{xjtu} has about 20{,}000 smartphone images of 100 subjects (200 hands), taken with two phones under natural light and flash. MPDv2~\cite{mpdv2} has 16{,}000 images of 200 subjects from two phone brands, with varied backgrounds and lighting. CASIA-MS~\cite{casiams} has about 7{,}200 contact-free images of 100 subjects in six spectral bands. We also use synthetic palmprints generated by Diff-Palm~\cite{DiffPalm}, and real hand images from 11K Hands~\cite{11k_hands} (palmar side), the bispectral hand database of Ferrer et al.~\cite{GDPS}, and the Human Palm Images collection~\cite{feyiamujo2023humanpalm}.

\noindent\textbf{Evaluation Metrics.} We use cosine similarity $s(x,x')=e(x)^{\top}e(x')$ between the $\ell_2$-normalised embeddings of the frozen encoder, and report both metrics in percent. \emph{Rank-1 accuracy} (R1) is the fraction of probe images whose most similar gallery image has the same identity (higher is better). For verification, every probe is compared with every gallery image and a pair is accepted when $s\ge\eta$. The false acceptance rate $\mathrm{FAR}(\eta)$ is the fraction of different-identity pairs accepted, and the false rejection rate $\mathrm{FRR}(\eta)$ is the fraction of same-identity pairs rejected. The \emph{equal error rate} EER is the error at the threshold where the two are equal,
\begin{equation}
    \mathrm{EER}=\mathrm{FAR}(\eta^\ast)=\mathrm{FRR}(\eta^\ast),
\end{equation}
where, since both rates are step functions, $\eta^\ast$ is the threshold minimizing $|\mathrm{FAR}(\eta)-\mathrm{FRR}(\eta)|$ and we report the average of the two rates there (lower is better).

\noindent\textbf{Evaluation settings.} \emph{Cross-domain} experiments pre-train on some acquisition domains of one dataset and test whether the encoder generalizes to new identities, new domains, or both: \emph{Seen-Domain Unseen-ID} tests identities not used in pre-training under the pre-training conditions, \emph{Unseen-Domain Seen-ID} tests the pre-training identities under held-out conditions, and \emph{Unseen-Domain Unseen-ID} combines both shifts. \emph{Cross-dataset} experiments pre-train on several datasets and test on a held-out dataset captured with different sensors. Besides the seen datasets and the \emph{zero-shot} test, we train a linear adapter on the frozen encoder with 20\% of the target data, in two ways: \emph{held-out IDs} uses 20\% of the identities and tests on the remaining ones, and \emph{enrolled IDs} uses 20\% of the samples of every identity.

\subsection{Experimental Results}

\subsubsection{Cross-domain evaluation}
As shown in Tables~\ref{tab:results_xpalm_three_settings} and~\ref{tab:results_xjtu_stacked}, Palm-JEPA obtains the best EER and R1 in all scenarios, with a single tie with C-JEPA. The margins are largest when the domain changes. On XJTU-UP, Palm-JEPA roughly halves the Unseen-Domain Seen-ID EER of the second-best method ($13.97$ vs.\ $24.66$ for IN, $10.13$ vs.\ $19.77$ for IN+IF, and $9.09$ vs.\ $19.84$ for HN+HF) and lowers the Unseen-Domain Unseen-ID EER by $3.8$--$8.4$ points. In these settings the appearance changes while the line structure is largely preserved, which is what structural anchoring and synthetic perturbation target. X-Palm is much harder for all methods (EER of $20$--$46\%$). Here the EER margins are smaller (up to $3.4$ points), and the R1 gains reach $3.1$--$10.1$ points in the device splits. 

\subsubsection{Cross-dataset evaluation}
Tables~\ref{tab:results_cross_dataset_xjtu} and~\ref{tab:results_cross_dataset_xpalm} show that on the seen datasets Palm-JEPA has by far the lowest EER ($12.12$ vs.\ $26.05$ and $4.58$ vs.\ $21.78$) and the highest R1. On the unseen dataset, its zero-shot R1 is the highest by a wide margin ($91.39$ vs.\ $74.75$ on XJTU-UP and $25.19$ vs.\ $16.73$ on X-Palm), but its zero-shot EER is not the best: it is second on XJTU-UP ($21.01$ vs.\ $19.62$ for DMT-JEPA) and among the weakest on X-Palm ($45.69$ vs.\ $42.45$ for C-JEPA). R1 depends only on the ranking of the gallery scores of each probe, whereas EER applies one global threshold to all pairs. This suggests that the Palm-JEPA embeddings keep identity information on the new sensor, but that their genuine and impostor scores are poorly calibrated there. A linear adapter trained on 20\% of the target data removes this gap: Palm-JEPA then obtains the best EER and R1 in both settings, with large margins on XJTU-UP (EER $9.16$ vs.\ $16.15$ with held-out IDs and $5.74$ vs.\ $13.44$ with enrolled IDs; R1 above $91\%$ vs.\ at most $71.3\%$) and on X-Palm (EER $25.64$ vs.\ $30.50$ and $27.48$ vs.\ $32.28$; R1 about twice that of the best baseline). Since a new sensor usually comes with some enrollment data, the adapted settings are the most relevant in practice. Absolute results on X-Palm remain low for all methods, which reflects its more than 80 device models and variations.

\begin{table}[t]
\centering
\footnotesize
\setlength{\tabcolsep}{3pt}
\caption{Ablation of the two components (pre-trained on MPDv2). SA: Structural Anchoring; SDP: Synthetic Domain Perturbation. Seen: MPDv2; Unseen: zero-shot on XJTU-UP. EER and R1 in \%, mean $\pm$ std over 3 runs. \textbf{Bold}: best; \underline{underline}: second best.}
\label{tab:ablation_comps}
\resizebox{\columnwidth}{!}{%
\begin{tabular}{lcc|cc|cc}
\toprule
\multirow{2}{*}{Method} & \multirow{2}{*}{SA} & \multirow{2}{*}{SDP} & \multicolumn{2}{c|}{Seen (MPDv2)} & \multicolumn{2}{c}{Unseen (XJTU-UP)} \\
 & & & EER$\downarrow$ & R1$\uparrow$ & EER$\downarrow$ & R1$\uparrow$ \\
\midrule
I-JEPA            &            &            & $29.82\pm0.91$ & $36.52\pm0.78$ & $45.83\pm0.38$ & $45.08\pm0.66$ \\
I-JEPA            & \checkmark &            & $\underline{9.33\pm0.57}$  & $\mathbf{90.90\pm0.49}$ & $42.33\pm1.41$ & $\underline{59.22\pm1.62}$ \\
I-JEPA            &            & \checkmark & $26.43\pm0.79$ & $69.01\pm0.88$ & $\underline{38.80\pm1.32}$ & $51.48\pm1.98$ \\
\rowcolor{gray!15}
Palm-JEPA         & \checkmark & \checkmark & $\mathbf{8.37\pm0.19}$ & $\underline{90.82\pm0.46}$ & $\mathbf{32.27\pm0.87}$ & $\mathbf{82.43\pm0.23}$ \\

\bottomrule
\end{tabular}%
}
\end{table}

\subsubsection{Ablation Study}

\paragraph{Contribution of each component.}
Table~\ref{tab:ablation_comps} isolates the two components on I-JEPA. The two components address different weaknesses. Structural Anchoring mainly improves discrimination on the seen dataset: it lowers the EER of I-JEPA from $29.82\%$ to $9.33\%$ and raises R1 from $36.52\%$ to $90.90\%$, confirming that predicting line descriptors makes the representation identity-aware. On its own, however, it transfers poorly to XJTU-UP ($42.33\%$ EER), since the encoder can still rely on the appearance of the training domain. Synthetic Domain Perturbation acts as a complementary component: it brings the larger gain on the unseen dataset ($45.83\%\rightarrow38.80\%$ EER) but helps less on the seen one ($26.43\%$ EER), because perturbation alone does not tell the encoder which structure to keep. Combined, the two components are complementary: Palm-JEPA reduces the zero-shot EER on XJTU-UP to $32.27\%$ and raises R1 to $82.43\%$, gains of $13.56$ and $37.35$ points over I-JEPA, while keeping the seen-dataset accuracy of Structural Anchoring ($8.37\%$ EER, $90.82\%$ R1). 

\paragraph{Structural target.}
Table~\ref{tab:ablation_struct_target} replaces the Gabor descriptor of Structural Anchoring with other hand-crafted structure targets while keeping all other settings fixed: rotation-invariant uniform Local Binary Patterns (LBP)~\cite{lbp}, oriented first-derivative energy from Sobel gradients (Sobel)~\cite{sobel}, and Histograms of Oriented Gradients (HOG)~\cite{hog}. The results follow how much line information each target encodes. LBP is the weakest in all four columns, with a zero-shot EER of $37.16\%$ on XJTU-UP compared with $32.27$--$33.70\%$ for the oriented targets. Among the oriented targets, Gabor gives clearly the strongest discrimination on the seen dataset ($8.37\%$ EER and $90.82\%$ R1, compared with $11.99\%$ and $86.76\%$ for the next best, HOG) and the lowest zero-shot EER on XJTU-UP ($32.27\%$), while HOG reaches a slightly higher zero-shot R1 ($82.50\%$ vs.\ $82.43\%$). These trends indicate that the multi-scale oriented Gabor filter bank captures the line structure of palmprints more effectively than the other candidates.

\begin{table}[t]
\centering
\footnotesize
\setlength{\tabcolsep}{3pt}
\caption{Ablation of the structural target (pre-trained on MPDv2). Seen: MPDv2; Unseen: zero-shot on XJTU-UP. EER and R1 in \%, mean $\pm$ std over 3 runs. \textbf{Bold}: best; \underline{underline}: second best.}
\label{tab:ablation_struct_target}
\resizebox{\columnwidth}{!}{%
\begin{tabular}{l|cc|cc}
\toprule
\multirow{2}{*}{Structural target} & \multicolumn{2}{c|}{Seen (MPDv2)} & \multicolumn{2}{c}{Unseen (XJTU-UP)} \\
 & EER$\downarrow$ & R1$\uparrow$ & EER$\downarrow$ & R1$\uparrow$ \\
\midrule
LBP            & $17.54\pm0.51$ & $69.88\pm0.28$ & $37.16\pm0.49$ & $69.54\pm0.29$ \\
Sobel          & $14.76\pm0.67$ & $82.44\pm0.34$ & $\underline{32.53\pm0.56}$ & $79.41\pm0.88$ \\
HOG            & $\underline{11.99\pm0.72}$ & $\underline{86.76\pm0.44}$ & $33.70\pm0.98$ & $\mathbf{82.50\pm0.59}$ \\
\rowcolor{gray!15}
Gabor (ours)   & $\mathbf{8.37\pm0.19}$ & $\mathbf{90.82\pm0.46}$ & $\mathbf{32.27\pm0.87}$ & $\underline{82.43\pm0.23}$ \\
\bottomrule
\end{tabular}%
}
\end{table}

\section{Conclusion}
We introduced Palm-JEPA, a self-supervised framework that adapts I-JEPA to palmprint recognition under domain shift. Structural Anchoring tells the encoder \emph{what} to represent, the oriented line structure that carries identity, and Synthetic Domain Perturbation tells it \emph{what} to ignore, the appearance changes. Together, they focus attention on the principal lines and creases and give the best results in nearly all cross-domain and cross-dataset settings on X-Palm and XJTU-UP, at the inference cost of I-JEPA. 

\section*{LLM Usage Statement}
We used Claude (Anthropic) in an assistive role, to edit and refine content produced by the authors. Specifically, it was used for editing and refining the text of the paper, for editing and refining the author-produced related work, and for editing and refining the code and implementation. No LLM or AI tool was used for the design, execution or analysis of the experiments, for synthetic data, dataset creation or annotation, or for research ideas, hypotheses, claims or conclusions. The authors take full responsibility for all submitted content, regardless of any LLM or AI-tool use.

{
    \small
    \bibliographystyle{ieeenat_fullname}
    \bibliography{main}

@String(CVPR= {IEEE Conf. Comput. Vis. Pattern Recog.})

@String(ICCV= {Int. Conf. Comput. Vis.})

@String(ICPR = {Int. Conf. Pattern Recog.})

@String(ICASSP=	{ICASSP})

@String(CVPR  = {CVPR})

@String(ICCV  = {ICCV})

@String(ICPR  = {ICPR})

@article{BYOL,
  title={Bootstrap your own latent-a new approach to self-supervised learning},
  author={Grill, Jean-Bastien and Strub, Florian and Altch{\'e}, Florent and Tallec, Corentin and Richemond, Pierre and Buchatskaya, Elena and Doersch, Carl and Avila Pires, Bernardo and Guo, Zhaohan and Gheshlaghi Azar, Mohammad and others},
  journal={Advances in neural information processing systems},
  volume={33},
  pages={21271--21284},
  year={2020}
}

@inproceedings{SimSiam,
  title={Exploring simple siamese representation learning},
  author={Chen, Xinlei and He, Kaiming},
  booktitle={2021 IEEE/CVF conference on computer vision and pattern recognition (CVPR)},
  pages={15745--15753},
  year={2021},
  organization={IEEE}
}

@inproceedings{BarlowTwins,
  title={Barlow twins: Self-supervised learning via redundancy reduction},
  author={Zbontar, Jure and Jing, Li and Misra, Ishan and LeCun, Yann and Deny, St{\'e}phane},
  booktitle={International conference on machine learning},
  pages={12310--12320},
  year={2021},
  organization={PMLR}
}

@article{VICReg,
  title={Vicreg: Variance-invariance-covariance regularization for self-supervised learning},
  author={Bardes, Adrien and Ponce, Jean and LeCun, Yann},
  journal={arXiv preprint arXiv:2105.04906},
  year={2021}
}

@inproceedings{MAE,
  title={Masked autoencoders are scalable vision learners},
  author={He, Kaiming and Chen, Xinlei and Xie, Saining and Li, Yanghao and Doll{\'a}r, Piotr and Girshick, Ross},
  booktitle={2022 IEEE/CVF conference on computer vision and pattern recognition (CVPR)},
  pages={15979--15988},
  year={2022},
  organization={IEEE}
}

@inproceedings{MaskFeat,
  title={Masked feature prediction for self-supervised visual pre-training},
  author={Wei, Chen and Fan, Haoqi and Xie, Saining and Wu, Chao-Yuan and Yuille, Alan and Feichtenhofer, Christoph},
  booktitle={2022 IEEE/CVF conference on computer vision and pattern recognition (CVPR)},
  pages={14648--14658},
  year={2022},
  organization={IEEE}
}

@inproceedings{DINO,
  title={Emerging properties in self-supervised vision transformers},
  author={Caron, Mathilde and Touvron, Hugo and Misra, Ishan and J{\'e}gou, Herv{\'e} and Mairal, Julien and Bojanowski, Piotr and Joulin, Armand},
  booktitle={2021 IEEE/CVF international conference on computer vision (ICCV)},
  pages={9630--9640},
  year={2021},
  organization={IEEE}
}

@inproceedings{JEPA,
  title={Self-supervised learning from images with a joint-embedding predictive architecture},
  author={Assran, Mahmoud and Duval, Quentin and Misra, Ishan and Bojanowski, Piotr and Vincent, Pascal and Rabbat, Michael and LeCun, Yann and Ballas, Nicolas},
  booktitle={2023 IEEE/CVF Conference on Computer Vision and Pattern Recognition (CVPR)},
  pages={15619--15629},
  year={2023},
  organization={IEEE}
}

@article{C-JEPA,
  title={Connecting joint-embedding predictive architecture with contrastive self-supervised learning},
  author={Mo, Shentong and Tong, Shengbang},
  journal={Advances in neural information processing systems},
  volume={37},
  pages={2348--2377},
  year={2024}
}

@article{DINOv2,
  title={Dinov2: Learning robust visual features without supervision},
  author={Oquab, Maxime and Darcet, Timoth{\'e}e and Moutakanni, Th{\'e}o and Vo, Huy and Szafraniec, Marc and Khalidov, Vasil and Fernandez, Pierre and Haziza, Daniel and Massa, Francisco and El-Nouby, Alaaeldin and others},
  journal={arXiv preprint arXiv:2304.07193},
  year={2023}
}

@article{DMT-JEPA,
  title={DMT-JEPA: Discriminative masked targets for joint-embedding predictive architecture},
  author={Mo, Shentong and Yun, Sukmin},
  journal={arXiv preprint arXiv:2405.17995},
  year={2024}
}

@article{LeJEPA,
  title={{LeJEPA}: Provable and scalable self-supervised learning without the heuristics},
  author={Balestriero, Randall and LeCun, Yann},
  journal={arXiv preprint arXiv:2511.08544},
  year={2025}
}

@article{VAE,
  title={Auto-encoding variational {B}ayes},
  author={Kingma, Diederik P and Welling, Max},
  journal={arXiv preprint arXiv:1312.6114},
  year={2013}
}

@inproceedings{SimCLR,
  title={A simple framework for contrastive learning of visual representations},
  author={Chen, Ting and Kornblith, Simon and Norouzi, Mohammad and Hinton, Geoffrey},
  booktitle={International conference on machine learning},
  pages={1597--1607},
  year={2020},
  organization={PMLR}
}

@inproceedings{MoCo,
  title={Momentum contrast for unsupervised visual representation learning},
  author={He, Kaiming and Fan, Haoqi and Wu, Yuxin and Xie, Saining and Girshick, Ross},
  booktitle=CVPR,
  pages={9729--9738},
  year={2020}
}

@article{gabor1,
  title={Online palmprint identification},
  author={Zhang, David and Kong, Wai-Kin and You, Jane and Wong, Michael},
  journal={IEEE Transactions on pattern analysis and machine intelligence},
  volume={25},
  number={9},
  pages={1041--1050},
  year={2003},
  publisher={IEEE}
}

@article{oord2018cpc,
  title={Representation learning with contrastive predictive coding},
  author={Oord, Aaron van den and Li, Yazhe and Vinyals, Oriol},
  journal={arXiv preprint arXiv:1807.03748},
  year={2018}
}

@article{bengio2013representation,
  title={Representation learning: A review and new perspectives},
  author={Bengio, Yoshua and Courville, Aaron and Vincent, Pascal},
  journal={IEEE transactions on pattern analysis and machine intelligence},
  volume={35},
  number={8},
  pages={1798--1828},
  year={2013},
  publisher={IEEE}
}

@article{achille2018emergence,
  title={Emergence of invariance and disentanglement in deep representations},
  author={Achille, Alessandro and Soatto, Stefano},
  journal={Journal of Machine Learning Research},
  volume={19},
  number={50},
  pages={1--34},
  year={2018}
}

@article{ungureanu2020toward,
  title={Toward unconstrained palmprint recognition on consumer devices: A literature review},
  author={Ungureanu, Adrian-Stefan and Salahuddin, Saqib and Corcoran, Peter},
  journal={IEEE Access},
  volume={8},
  pages={86130--86148},
  year={2020},
  publisher={IEEE}
}

@article{xpalm,
  title={X-Palm: Paired Multispectral-to-Smartphone Dataset for Cross-Domain Palmprint Authentication},
  author={Seyedmohammadi, Jamal and Ng, Pai Chet and Genovese, Angelo and Chi, Zhixiang and Lee, Jeannie and Plataniotis, Konstantinos N},
  journal = {Advances in Neural Information Processing Systems - Evaluations \& Datasets Track},
  year={2026}
}

@inproceedings{xjtu,
  title={Efficient deep palmprint recognition via distilled hashing coding},
  author={Shao, Huikai and Zhong, Dexing and Du, Xuefeng},
  booktitle={Proceedings of the IEEE/CVF conference on computer vision and pattern recognition workshops},
  pages={714--723},
  year={2019}
}

@inproceedings{casiams,
  title={Multispectral palm image fusion for accurate contact-free palmprint recognition},
  author={Hao, Ying and Sun, Zhenan and Tan, Tieniu and Ren, Chao},
  booktitle={2008 15th IEEE International Conference on Image Processing},
  pages={281--284},
  year={2008},
  organization={IEEE}
}

@article{mpdv2,
  title={Towards Palmprint Verification on Smartphones},
  author={Zhang, Yingyi and Zhang, Lin and Zhang, Ruixin and Li, Shaoxin and Li, Jilin and Huang, Feiyue},
  journal={arXiv preprint arXiv:2003.13266},
  year={2020}
}

@article{KongGabor2003,
  title={Palmprint feature extraction using 2-D Gabor filters},
  author={Kong, Wai Kin and Zhang, David and Li, Wenxin},
  journal={Pattern recognition},
  volume={36},
  number={10},
  pages={2339--2347},
  year={2003},
  publisher={Elsevier}
}

@inproceedings{KongCompCode2004,
  title={Competitive coding scheme for palmprint verification},
  author={Kong, AW-K and Zhang, David},
  booktitle={Proceedings of the 17th International Conference on Pattern Recognition, 2004. ICPR 2004.},
  volume={1},
  pages={520--523},
  year={2004},
  organization={IEEE}
}

@inproceedings{SACNet,
  title={Scale-aware competition network for palmprint recognition},
  author={Gao, Chengrui and Yang, Ziyuan and Zhu, Min and Teoh, Andrew Beng Jin},
  booktitle={ICASSP 2024-2024 IEEE International Conference on Acoustics, Speech and Signal Processing (ICASSP)},
  pages={4580--4584},
  year={2024},
  organization={IEEE}
}

@inproceedings{DiffPalm,
  title={Diff-palm: Realistic palmprint generation with polynomial creases and intra-class variation controllable diffusion models},
  author={Jin, Jianlong and Zhao, Chenglong and Zhang, Ruixin and Shang, Sheng and Xu, Jianqing and Zhang, Jingyun and Wang, ShaoMing and Zhao, Yang and Ding, Shouhong and Jia, Wei and others},
  booktitle={2025 IEEE/CVF Conference on Computer Vision and Pattern Recognition (CVPR)},
  pages={26367--26376},
  year={2025},
  organization={IEEE}
}

@article{SSLAUL,
  title={Deep palmprint recognition algorithm based on self-supervised learning and uncertainty loss},
  author={Fan, Rui and Han, Xiaohong},
  journal={Signal, Image and Video Processing},
  volume={18},
  number={5},
  pages={4661--4673},
  year={2024},
  publisher={Springer}
}

@article{VJEPAFER,
  title={Video Joint-Embedding Predictive Architectures for Facial Expression Recognition},
  author={Eing, Lennart and Luna-Jim{\'e}nez, Cristina and Mertes, Silvan and Andr{\'e}, Elisabeth},
  journal={arXiv preprint arXiv:2601.09524},
  year={2026}
}

@article{MeFEm,
  title={Mefem: Medical face embedding model},
  author={Borets, Yury and Botman, Stepan},
  journal={arXiv preprint arXiv:2602.14672},
  year={2026}
}

@inproceedings{SJEPA,
  title={S-jepa: A joint embedding predictive architecture for skeletal action recognition},
  author={Abdelfattah, Mohamed and Alahi, Alexandre},
  booktitle={European Conference on Computer Vision},
  pages={367--384},
  year={2024},
  organization={Springer}
}

@article{GaitJEPA,
  title={GaitJEPA: How far can we go with JEPA on binary silhouettes for gait recognition?},
  author={Jimenez, Manuel J Marin-Jimenez Isabel and Munoz-Salinas, Velasco Rafael}
}

@article{HumanJEPA,
  title={Human-JEPA: A Human-Centric Vision Model that Perceives and Anticipates},
  author={Wei, Hui and Sun, Licai and Zhao, Guoying},
  journal={arXiv preprint arXiv:2608.21160},
  year={2026}
}

@article{VJEPA,
  title={Revisiting feature prediction for learning visual representations from video},
  author={Bardes, Adrien and Garrido, Quentin and Ponce, Jean and Chen, Xinlei and Rabbat, Michael and LeCun, Yann and Assran, Mahmoud and Ballas, Nicolas},
  journal={arXiv preprint arXiv:2404.08471},
  year={2024}
}

@article{PalmNet,
  title={PalmNet: Gabor-PCA convolutional networks for touchless palmprint recognition},
  author={Genovese, Angelo and Piuri, Vincenzo and Plataniotis, Konstantinos N and Scotti, Fabio},
  journal={IEEE Transactions on Information Forensics and Security},
  volume={14},
  number={12},
  pages={3160--3174},
  year={2019},
  publisher={IEEE}
}

@article{CompNet,
  title={CompNet: Competitive neural network for palmprint recognition using learnable Gabor kernels},
  author={Liang, Xu and Yang, Jinyang and Lu, Guangming and Zhang, David},
  journal={IEEE Signal Processing Letters},
  volume={28},
  pages={1739--1743},
  year={2021},
  publisher={IEEE}
}

@article{CCNet,
  title={Comprehensive competition mechanism in palmprint recognition},
  author={Yang, Ziyuan and Huangfu, Huijie and Leng, Lu and Zhang, Bob and Teoh, Andrew Beng Jin and Zhang, Yi},
  journal={IEEE Transactions on Information Forensics and Security},
  volume={18},
  pages={5160--5170},
  year={2023},
  publisher={IEEE}
}

@article{11k_hands,
  title={11K Hands: Gender recognition and biometric identification using a large dataset of hand images},
  author={Afifi, Mahmoud},
  journal={Multimedia Tools and Applications},
  volume={78},
  number={15},
  pages={20835--20854},
  year={2019},
  publisher={Springer}
}

@inproceedings{GDPS,
  title={BiSpectral contactless hand based biometric system},
  author={Ferrer, Miguel A and Vargas, Francisco and Morales, Aythami},
  booktitle={CONATEL 2011},
  pages={1--6},
  year={2011},
  organization={IEEE}
}

@misc{feyiamujo2023humanpalm,
  author       = {Feyisayo Amujoyegbe},
  title        = {Human Palm Images},
  year         = {2023},
  publisher    = {Kaggle}
}

@inproceedings{hog,
  title={Histograms of oriented gradients for human detection},
  author={Dalal, Navneet and Triggs, Bill},
  booktitle={2005 IEEE computer society conference on computer vision and pattern recognition (CVPR'05)},
  volume={1},
  pages={886--893},
  year={2005},
  organization={Ieee}
}

@article{lbp,
  title={Multiresolution gray-scale and rotation invariant texture classification with local binary patterns},
  author={Ojala, Timo and Pietikainen, Matti and Maenpaa, Topi},
  journal={IEEE Transactions on pattern analysis and machine intelligence},
  volume={24},
  number={7},
  pages={971--987},
  year={2002},
  publisher={IEEE}
}

@article{sobel,
  title={A 3x3 isotropic gradient operator for image processing},
  author={Sobel, Irwin and Feldman, Gary and others},
  journal={a talk at the Stanford Artificial Project in},
  volume={1968},
  pages={271--272},
  year={1968}
}
}

\clearpage
\setcounter{page}{1}

\twocolumn[{%
  \centering
  {\Large \textbf{\thetitle}\par}
  \vspace{0.5em}
  {\Large Supplementary Material\par}
  \vspace{1.5em}
  \refstepcounter{table}\label{tab:ablation_components}
  \noindent\begin{minipage}{\textwidth}
  \small
  \textbf{Table \thetable.}\ \textbf{Contribution of each component.}
  Pre-trained on MPDv2; evaluated on XJTU-UP (unseen dataset).
  SA: Structural Anchoring; SDP: Synthetic Domain Perturbation.
  EER (\%) $\downarrow$, Rank-1 (\%) $\uparrow$; mean $\pm$ std over 3 runs.
  \textbf{Bold}: best; \underline{underline}: second best within each method block.
  \end{minipage}
  \par\vspace{0.6em}
  \small
  \setlength{\tabcolsep}{5pt}
  \begin{tabularx}{\textwidth}{lcc*{4}{>{\centering\arraybackslash}X}}
  \toprule
  & & & \multicolumn{2}{c}{MPDv2 (seen dataset)} & \multicolumn{2}{c}{XJTU-UP (unseen dataset)} \\
  \cmidrule(lr){4-5}\cmidrule(lr){6-7}
  Method & SA & SDP & EER $\downarrow$ & Rank-1 $\uparrow$ & EER $\downarrow$ & Rank-1 $\uparrow$ \\
  \midrule
  I-JEPA    &            &            & $29.82\pm0.91$ & $36.52\pm0.78$ & $45.83\pm0.38$ & $45.08\pm0.66$ \\
  I-JEPA    & \checkmark &            & $\underline{9.33\pm0.57}$ & $\mathbf{90.90\pm0.49}$ & $42.33\pm1.41$ & $\underline{59.22\pm1.62}$ \\
  I-JEPA    &            & \checkmark & $26.43\pm0.79$ & $69.01\pm0.88$ & $\underline{38.80\pm1.32}$ & $51.48\pm1.98$ \\
  \rowcolor{gray!15}
  Palm-JEPA & \checkmark & \checkmark & $\mathbf{8.37\pm0.19}$ & $\underline{90.82\pm0.46}$ & $\mathbf{32.27\pm0.87}$ & $\mathbf{82.43\pm0.23}$ \\
  \midrule
  DMT-JEPA  &            &            & $26.12\pm1.55$ & $68.21\pm1.79$ & $45.47\pm2.18$ & $35.41\pm1.13$ \\
  DMT-JEPA  & \checkmark &            & $\underline{11.29\pm2.33}$ & $\mathbf{88.97\pm1.72}$ & $41.05\pm2.12$ & $\underline{63.07\pm1.79}$ \\
  DMT-JEPA  &            & \checkmark & $28.15\pm2.56$ & $67.29\pm2.19$ & $\underline{40.37\pm0.93}$ & $60.66\pm2.30$ \\
  DMT-JEPA  & \checkmark & \checkmark & $\mathbf{10.33\pm1.36}$ & $\underline{88.37\pm1.87}$ & $\mathbf{30.55\pm1.61}$ & $\mathbf{83.57\pm1.32}$ \\
  \midrule
  C-JEPA    &            &            & $30.89\pm3.65$ & $35.83\pm2.78$ & $43.26\pm0.82$ & $57.06\pm1.45$ \\
  C-JEPA    & \checkmark &            & $\underline{9.16\pm2.38}$ & $\underline{90.91\pm1.41}$ & $42.10\pm2.89$ & $\underline{58.80\pm3.32}$ \\
  C-JEPA    &            & \checkmark & $25.96\pm3.65$ & $69.67\pm3.14$ & $\underline{35.25\pm2.88}$ & $54.47\pm1.90$ \\
  C-JEPA    & \checkmark & \checkmark & $\mathbf{7.94\pm2.50}$ & $\mathbf{90.96\pm1.49}$ & $\mathbf{33.74\pm2.25}$ & $\mathbf{79.98\pm3.84}$ \\
  \bottomrule
  \end{tabularx}
  \vspace{2em}
}]

\begin{table*}[t]
\centering
\caption{\textbf{Structural Anchoring loss.}
Trained on X-Palm; evaluated on XJTU-UP (cross-dataset) and on X-Palm (seen domain, seen identities).
Only the loss between the predicted and the target structure descriptor changes.
EER (\%) $\downarrow$, Rank-1 (\%) $\uparrow$; mean $\pm$ std over 3 runs; best in bold.}
\label{tab:sa_loss}
\small
\setlength{\tabcolsep}{5pt}
\begin{tabularx}{\textwidth}{l*{4}{>{\centering\arraybackslash}X}}
\toprule
& \multicolumn{2}{c}{X-Palm (seen-dataset)} & \multicolumn{2}{c}{X-Palm $\rightarrow$ XJTU-UP (cross-dataset)} \\
\cmidrule(lr){2-3}\cmidrule(lr){4-5}
Structural loss & EER $\downarrow$ & Rank-1 $\uparrow$ & EER $\downarrow$ & Rank-1 $\uparrow$ \\
\midrule
Cosine             & $32.28\pm0.97$ & $40.03\pm1.21$ & $25.35\pm0.74$ & $67.70\pm1.23$ \\
$\ell_2$           & $31.03\pm0.63$ & $38.76\pm1.43$ & $\mathbf{25.28\pm0.76}$ & $69.92\pm0.82$ \\
Smooth-$\ell_1$    & $34.95\pm1.69$ & $25.38\pm2.87$ & $25.32\pm0.68$ & $70.23\pm1.18$ \\
InfoNCE (ours)     & $\mathbf{26.53\pm0.27}$ & $\mathbf{42.33\pm1.59}$ & $28.19\pm0.33$ & $\mathbf{81.60\pm1.58}$ \\
\bottomrule
\end{tabularx}
\end{table*}

\section{Effectiveness of Palm-JEPA components}
\label{sec:components}

Palm-JEPA adds two components to I-JEPA: Structural Anchoring (SA), which asks the predictor to
recover a structure descriptor of the hidden patches, and Synthetic Domain Perturbation (SDP), which corrupts the
context view (Sec.~\ref{sec:domain_shift}). We assess the contribution of each component and whether the components
generalise to other JEPA variants by applying them to I-JEPA, C-JEPA and DMT-JEPA. Each method is trained without
either component, with SA only, with SDP only, and with both; I-JEPA with both components is Palm-JEPA. We pre-train
on MPDv2 and evaluate on XJTU-UP (unseen domain), using the
same backbone, training set and schedule for every row of Table~\ref{tab:ablation_components}. 

\textbf{Structural Anchoring} drives the accuracy on the seen domain. For I-JEPA it lowers the seen EER from $29.82$ to
$9.33$ and raises the seen Rank-1 from $36.52$ to $90.90$; the same pattern holds for DMT-JEPA ($26.12\rightarrow11.29$ EER,
$68.21\rightarrow88.97$ Rank-1) and C-JEPA ($30.89\rightarrow9.16$ EER, $35.83\rightarrow90.91$ Rank-1). Structural Anchoring also improves the unseen dataset, but its gains there are clearly smaller than on the seen dataset.
\textbf{Synthetic Domain Perturbation} consistently lowers the unseen EER: from $45.83$ to $38.80$ for I-JEPA,
from $45.47$ to $40.37$ for DMT-JEPA and from $43.26$ to $35.25$ for C-JEPA. The unseen Rank-1 rises for I-JEPA 
($45.08\rightarrow51.48$) and DMT-JEPA ($35.41\rightarrow60.66$), but drops slightly for C-JEPA
($57.06\rightarrow54.47$). On the seen dataset, SDP raises the Rank-1 of I-JEPA and C-JEPA by about $33$ points
($36.52\rightarrow69.01$ and $35.83\rightarrow69.67$) and lowers their EER by $3.4$ and $4.9$ points, whereas
DMT-JEPA experiences smaller changes (Rank-1 $68.21\rightarrow67.29$, EER $26.12\rightarrow28.15$).

The two components are complementary. For I-JEPA, SA alone and SDP alone lower the unseen EER by $3.5$ and $7.0$ points
and raise the unseen Rank-1 by $14.1$ and $6.4$ points, whereas Palm-JEPA, which uses both, lowers the EER by $13.6$ points
and raises the Rank-1 by $37.4$ points, more than the sum of the individual gains. The same holds for C-JEPA, whose
unseen Rank-1 improves by $22.9$ points only when SA and SDP are used together, and for the unseen EER of DMT-JEPA
($14.9$ points with both, against $4.4$ and $5.1$ individually); the unseen Rank-1 gain of DMT-JEPA ($48.2$ points) is slightly smaller than the sum of the individual gains.
The components are therefore not specific to I-JEPA and can be combined with other JEPA-style
methods.

\subsection{Structural Anchoring Loss}
\label{sec:sa_loss}

We compare four losses between the $\ell_2$-normalised predicted descriptor $\hat d$ and the normalised target descriptor
$d$: the negative cosine similarity ($1-\cos(\hat d,d)$), the squared $\ell_2$ distance, the smooth-$\ell_1$ loss, and the InfoNCE loss used in Palm-JEPA, in which
every predicted patch must identify its own target among the targets of the other patches in the batch (temperature
$0.1$). The first three only pull each prediction toward its own target, whereas InfoNCE additionally pushes it away
from the targets of other patches. Only the loss form changes; all other settings, including the loss weight, are
fixed (Table~\ref{tab:sa_loss}).

The contrastive loss gives clearly the best retrieval accuracy. On XJTU-UP its Rank-1 is $81.60$, which is $11$ to $14$
points above the three regression-type losses ($67.70$ to $70.23$), and it is also the best on X-Palm in both metrics
(EER $26.53$, Rank-1 $42.33$). Its cross-dataset EER ($28.19$), however, is higher than that of the
other losses. The cosine, $\ell_2$ and smooth-$\ell_1$ losses behave alike on XJTU-UP (EER between $25.28$ and
$25.35$, Rank-1 between $67.70$ and $70.23$).

\section{Synthetic Domain Perturbation}
\label{sec:domain_shift}

Synthetic Domain Perturbation (SDP) exposes the context encoder to the appearance changes that separate palmprint
datasets, so that identity-related structure, rather than dataset-specific appearance, drives the prediction of the
masked targets. We group the simulated shifts into three families, \emph{Lighting},
\emph{Surface} and \emph{Device}, and compare each family and their union (\emph{All}). All operators are applied to the context view only, while the target branch sees the clean
image. Each operator is a batched pixel-space transform (Table~\ref{tab:corruption_ops}) that draws its own random
parameters per sample, so no two images in a batch receive the same perturbation.

Each training image is corrupted with probability $p{=}0.5$. A corrupted image receives a random subset of the
operators of the chosen family: each operator is enabled independently with probability $q{=}0.4$, and one operator
is enabled if none was selected. The selected operators are applied sequentially, each with a strength
$m=\sigma u$, where $u\sim\mathcal{U}(0.5,1)$ and the severity is $\sigma{=}0.6$, so the amount of corruption varies
across images and operators. The values of $p$ and $\sigma$ are shared by all families.

\emph{Lighting} models uncontrolled illumination during capture: exposure changes (kept mild so that images are never
unusably dark or saturated), directional side light and cast shadows. \emph{Surface} models the condition of the skin
rather than the camera: wet skin shows specular glints along the creases, and dirt adds smudges.
\emph{Device} models differences between cameras and image-processing pipelines: colour rendering, resolution,
sharpening or smoothing, local contrast, sensor noise and compression. \emph{All} combines the operators of the three
families (surface, lighting, device), with $q$ rescaled so that the expected
number of operators per corrupted image stays approximately the same as for a single family.

\begin{table*}[t]
\centering
\caption{\textbf{Operators of each corruption family.} $m=\sigma u$ is the per-sample strength ($\sigma{=}0.6$,
$u\sim\mathcal{U}(0.5,1)$); spatial sizes are relative to the image width $W$.}
\label{tab:corruption_ops}
\footnotesize
\setlength{\tabcolsep}{4pt}
\renewcommand{\arraystretch}{1.15}
\begin{tabularx}{\textwidth}{@{}llX@{}}
\toprule
Family & Operator & Simulation \\
\midrule
\multirow{3}{*}{Lighting}
 & Exposure & Signed knob $k\sim\mathcal{U}(-0.4,0.4)$. For $k<0$: under-exposure with gamma $1+0.3|k|$, gain $1-0.65|k|$. For $k>0$: gain $1+0.5k$ with a soft highlight roll-off ($\tanh$ above $0.8$). \\
 & Side light & Linear illumination gradient along a random direction (gain $1+0.65\,m\,v$, $v\in[-1,1]$ across the image) with a slight warm--cool tint. \\
 & Cast shadow & Soft-edged finger-like stripe or half-plane shadow that darkens by up to $0.6\,m$, with a slight blue tint. \\
\midrule
\multirow{2}{*}{Surface}
 & Wet & Hue-preserving darkening, richer colour and a small contrast boost, plus specular highlights along the palm lines: image brightness serves as a height map for a normal map, and a Blinn--Phong term (exponent $60$), modulated by a smooth random water film and a soft sheen, produces the glints. \\
 & Dirt & Brownish smudges: thresholded low-frequency noise (scale $0.05W$) blends the image with a brown tint at up to $55\%$ opacity. \\
\midrule
\multirow{6}{*}{Device}
 & Colour cast & Red/blue gain shift of up to $\pm14\%$, random $3{\times}3$ channel mixing ($\pm8\%$) and a saturation change. \\
 & Resolution & Down-sampling by a factor $1+1.2\,m$ followed by bicubic up-sampling. \\
 & Detail & Gaussian smoothing (denoising ISP, $\sigma_{\mathrm{b}}=0.012W\,m$) or unsharp masking (over-sharpening ISP, amount $1.5\,m$). \\
 & Local contrast & HDR-like boost of local luminance contrast (gain $0.8\,m$, scale $0.07W$). \\
 & Sensor noise & Poisson--Gaussian luminance noise with weaker chroma noise. \\
 & JPEG & Compression with quality $92-55\,m$. \\
\bottomrule
\end{tabularx}
\end{table*}

\subsection{Effect of the Corruption Family}
\label{sec:sdp_ablation}

We train Palm-JEPA on XJTU with each family in turn and evaluate on MPDv2
(Table~\ref{tab:corruption_types}). All variants use structural anchoring (SA) and differ only in the corruption family;
I-JEPA and I-JEPA\,+\,SA are the reference rows without corruption.
Adding lighting or device corruption to I-JEPA\,+\,SA clearly improves transfer to MPDv2, lowering the EER from
$35.98$ to $28.64$ and $30.20$ and raising Rank-1 from $41.72$ to $51.21$ and $55.12$, respectively. Surface corruption improves over I-JEPA (EER from
$43.11$ to $37.39$, Rank-1 from $29.21$ to $40.43$), though it does not improve over I-JEPA\,+\,SA. Combining all families gives the best cross-dataset result ($25.99$
EER, $59.16$ Rank-1), so the diversity of the simulated shifts matters more than any single
family.

\begin{table*}[t]
\centering
\caption{\textbf{Corruption type for synthetic domain perturbation in Palm-JEPA.}
Trained on XJTU; evaluated on MPDv2 (cross-dataset) and on XJTU (seen domain, seen identities).
Only the context view is corrupted, with lighting, surface, device, or all shift families.
EER (\%) $\downarrow$, Rank-1 (\%) $\uparrow$; mean $\pm$ std over 3 runs; best in bold.}
\label{tab:corruption_types}
\small
\setlength{\tabcolsep}{5pt}
\begin{tabularx}{\textwidth}{l*{4}{>{\centering\arraybackslash}X}}
\toprule
& \multicolumn{2}{c}{XJTU (seen-dataset)} & \multicolumn{2}{c}{XJTU $\rightarrow$ MPDv2 (cross-dataset)} \\
\cmidrule(lr){2-3}\cmidrule(lr){4-5}
Method & EER $\downarrow$ & Rank-1 $\uparrow$ & EER $\downarrow$ & Rank-1 $\uparrow$ \\
\midrule
I-JEPA                        & $29.71\pm0.54$ & $60.66\pm0.57$ & $43.11\pm0.86$ & $29.21\pm1.27$ \\
I-JEPA + SA                   & $1.48\pm0.08$  & $99.32\pm0.16$ & $35.98\pm1.13$ & $41.72\pm0.31$ \\
\midrule
I-JEPA + SA + SDP (Lighting)  & $1.61\pm0.15$  & $99.60\pm0.03$ & $28.64\pm1.49$ & $51.21\pm1.75$ \\
I-JEPA + SA + SDP (Surface)   & $\mathbf{1.24\pm0.08}$ & $\mathbf{99.68\pm0.09}$ & $37.39\pm0.52$ & $40.43\pm1.78$ \\
I-JEPA + SA + SDP (Device)    & $1.45\pm0.03$  & $99.57\pm0.13$ & $30.20\pm1.47$ & $55.12\pm0.96$ \\
I-JEPA + SA + SDP (All)       & $1.35\pm0.18$ & $\mathbf{99.68\pm0.07}$ & $\mathbf{25.99\pm0.19}$ & $\mathbf{59.16\pm1.62}$ \\
\bottomrule
\end{tabularx}
\end{table*}

\subsection{Corrupting the Target Branch}
\label{sec:sdp_target}

By default only the context view is corrupted, so the predictor must map a corrupted context onto the features that the EMA
teacher computes from the clean image. We test whether also corrupting the teacher input helps, with the \emph{all} family
in two variants: the target receives its own independent corruption draw, or the same draw as the context
(Table~\ref{tab:corrupt_target}).

\begin{table*}[t]
\centering
\caption{\textbf{Where the corruption is applied.} Palm-JEPA with the \emph{all} corruption family.
Trained on XJTU; evaluated on MPDv2 (cross-dataset) and on XJTU (seen domain, seen identities).
\emph{Context + target}: the teacher input is corrupted too, with an independent or the same draw as the context.
EER (\%) $\downarrow$, Rank-1 (\%) $\uparrow$; mean $\pm$ std over 3 runs; best in bold.}
\label{tab:corrupt_target}
\small
\setlength{\tabcolsep}{5pt}
\begin{tabularx}{\textwidth}{l*{4}{>{\centering\arraybackslash}X}}
\toprule
& \multicolumn{2}{c}{XJTU (seen-dataset)} & \multicolumn{2}{c}{XJTU $\rightarrow$ MPDv2 (cross-dataset)} \\
\cmidrule(lr){2-3}\cmidrule(lr){4-5}
Corrupted view(s) & EER $\downarrow$ & Rank-1 $\uparrow$ & EER $\downarrow$ & Rank-1 $\uparrow$ \\
\midrule
Context + target (independent draws) & $1.25\pm0.06$ & $99.60\pm0.14$ & $26.11\pm0.79$ & $58.85\pm1.30$ \\
Context + target (same draw)         & $\mathbf{1.21\pm0.08}$ & $\mathbf{99.73\pm0.05}$ & $26.03\pm1.38$ & $57.18\pm0.94$ \\
\midrule
Context only                         & $1.35\pm0.18$ & $99.68\pm0.07$ & $\mathbf{25.99\pm0.19}$ & $\mathbf{59.16\pm1.62}$ \\
\bottomrule
\end{tabularx}
\end{table*}

The cross-dataset EER is nearly identical across the settings, ranging only from $25.99\%$ to $26.11\%$, and Rank-1 is highest when only the context is corrupted ($59.16$), against $58.85$
with independent draws and $57.18$ with the same draw. A plausible reason is that a clean teacher gives the predictor a fixed reference toward
which differently corrupted views must converge, and this is what drives the invariance; with a corrupted teacher this
reference is partly lost. Since corrupting the target adds cost without benefit, we corrupt only the context view in all
other experiments.

\subsection{Attention Maps under Domain Shifts}
\begin{figure*}[t]
    \centering
    \includegraphics[width=\textwidth]{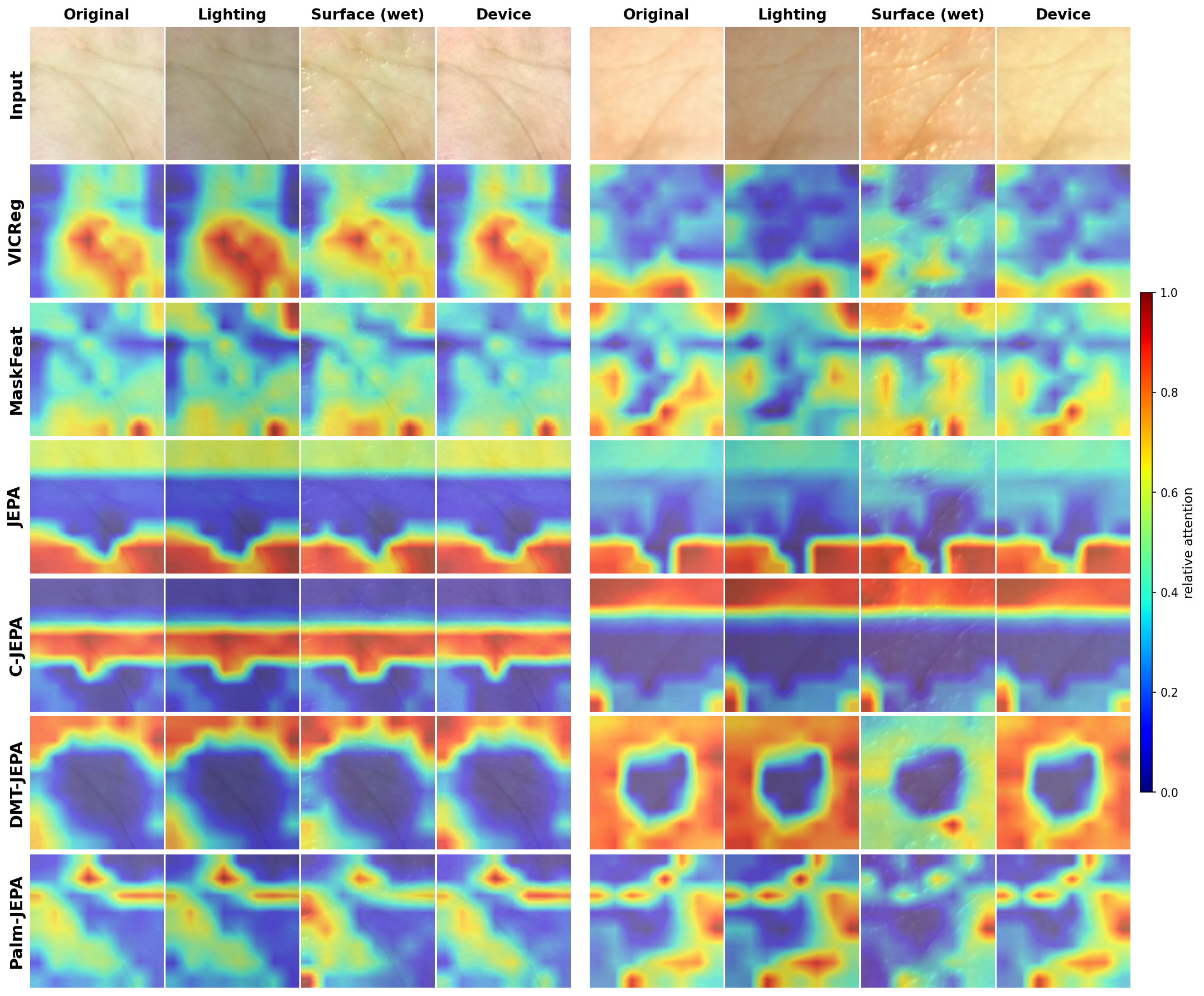}
    \caption{Attention maps of the pretrained encoders under input corruptions.
    For each palm, the top row shows the input (original, Lighting: reduced exposure, Surface: wet, and
    Device: simulated camera change); each following row shows the attention of one encoder (VICReg, MaskFeat,
    JEPA, C-JEPA, DMT-JEPA, Palm-JEPA) on exactly that input.}
    \label{fig:attn_combined}
\end{figure*}

Figure~\ref{fig:attn_combined} shows last-layer attention maps of the baselines on two palms under lighting, surface (wet) and device changes. Device  and lighting changes leave all maps nearly unchanged, whereas the wet corruption, whose specular glints add bright high-frequency spots, redistributes the attention of VICReg, MaskFeat and DMT-JEPA. I-JEPA and C-JEPA attend to broad horizontal bands, and DMT-JEPA to a ring around an ignored centre; VICReg and MaskFeat show scattered blobs that shift in different samples. Palm-JEPA concentrates its attention on a few compact regions, several near palm-lines, and keeps them under different corruptions.

\providecommand{\tbd}[1]{\textcolor{red}{\textbf{[#1]}}}
\newcolumntype{Y}{>{\raggedright\arraybackslash}X}

\section{Implementation Details}
\label{sec:details}

This section lists every setting needed to reproduce the results of the main paper. All methods are implemented in one
PyTorch code base and share the backbone, input pipeline and evaluation code (Table~\ref{tab:impl_shared}). Palm-JEPA is built on I-JEPA; its settings,
including those shared with I-JEPA, are in Table~\ref{tab:impl_palmjepa}.

\paragraph{Backbone, input and shared settings.}
Every method uses the same Vision Transformer encoder: width 256, depth 6, 8 heads, $14{\times}14$ patches on a
$112{\times}112$ input, giving $8{\times}8{=}64$ tokens and 4.91\,M parameters. There is no \texttt{[CLS]} token. At test
time, the final-layer tokens are averaged and $\ell_2$-normalised, and identities are matched by cosine similarity. For the
JEPA-family methods this is the target (EMA) encoder; for VICReg and MaskFeat it is the trained encoder. All inputs are the
region-of-interest (ROI) crops provided with each dataset, resized to $112{\times}112$. The seed of a run sets the weight
initialisation, the masks, the augmentations and the random splits of the evaluation protocols
(Sec.~\ref{sec:impl_eval}).

\begin{table}[t]
\centering
\small
\caption{Settings shared by all methods.}
\label{tab:impl_shared}
\begin{tabularx}{\columnwidth}{@{}lY@{}}
\toprule
Setting & Value \\
\midrule
Input & ROI, $112{\times}112$ RGB \\
Encoder & ViT, width 256, depth 6, 8 heads, MLP ratio 4, pre-norm \\
Patch size / tokens & $14{\times}14$ / $8{\times}8=64$ \\
Positional embedding & fixed 2-D sine--cosine \\
\texttt{[CLS]} token & none \\
Encoder parameters & 4.91\,M \\
Test embedding & $\ell_2$-normalised, 256-d \\
Augmentation & resize; random resized crop, scale $[0.7,1]$; horizontal flip ($p{=}0.5$); colour jitter (0.3, 0.3, 0.1, 0.05; $p{=}0.5$); Gaussian blur ($5{\times}5$, $\sigma\in[0.1,1]$; $p{=}0.3$); rotation $\pm15^\circ$ \\
Images per epoch & $8\times$ the training set \\
Epochs, batch size & 200, 64 \\
\bottomrule
\end{tabularx}
\end{table}

\paragraph{Baselines.}
I-JEPA, C-JEPA and DMT-JEPA share the context encoder, the EMA target encoder, the masking strategy and the optimiser of
Table~\ref{tab:impl_palmjepa} (first block). The masking parameters of I-JEPA assume a $14{\times}14$ grid; we scaled
them to our $8{\times}8$ grid (two target blocks of 6--9 patches each) and kept all other settings of the original recipe
where possible. C-JEPA adds a VICReg regulariser with
outer weight 0.001 and term weights 25, 25, 1 (invariance, variance, covariance). DMT-JEPA aggregates, for each target patch,
the $k{=}4$ most similar patches of its $3{\times}3$ neighbourhood (cosine similarity of target-encoder features) with a
cross-attention aggregation head, whose target-side copy is an EMA of the context-side head (momentum 0.996); the context
tokens are pooled by the context head before the predictor (1.40\,M parameters with the head), border patches with fewer
than $k$ neighbours are excluded from the loss.
VICReg and MaskFeat follow their official recipes, with the learning rate scaled linearly with the batch size as in the
original work; we changed only the settings that depend on the backbone width or on the 14-pixel patch size.

\paragraph{Palm-JEPA.}
Palm-JEPA uses the I-JEPA settings (first block of Table~\ref{tab:impl_palmjepa}) and adds two components. For structural anchoring, the Gabor bank (main paper, Eqs.~3--5) is applied to each colour
channel of the clean image, with zero padding so that the response keeps the image size. The descriptor of a patch is the
mean absolute response over its $14{\times}14$ pixels, $\ell_2$-normalised. The InfoNCE loss of Eq.~6 is computed over all
target patches of the mini-batch, $N_b = M\cdot B\cdot N_{\text{tgt}}$, where $N_{\text{tgt}}$ is the number of patches per
target block. For synthetic domain perturbation, the corruption
is applied to the context-encoder input, after the standard augmentation, and it uses the \emph{All} family; the target
encoder and the Gabor targets see the same image without the perturbation. The operators, the sampling of the operators and
of their strengths are described in Section~\ref{sec:domain_shift}
(Table~\ref{tab:corruption_ops}). All operators change only the pixel values, so the patch layout and the masks are
unchanged.

\begin{table}[t]
\centering
\small
\caption{Palm-JEPA. The first block lists the I-JEPA settings, which are shared with C-JEPA and DMT-JEPA; the other blocks list what Palm-JEPA adds.}
\label{tab:impl_palmjepa}
\begin{tabularx}{\columnwidth}{@{}lY@{}}
\toprule
Setting & Value \\
\midrule
\multicolumn{2}{@{}l}{\emph{Shared with I-JEPA}} \\
Target encoder & EMA of the context encoder, momentum $0.996{\to}1.0$ (linear) \\
Appearance predictor & ViT, width 128, depth 6, 2 heads, MLP ratio 4; learned mask token; 1.26\,M params \\
Target blocks $M$ & 2; scale $\mathcal{U}(0.10, 0.15)$ of 64 patches, aspect ratio $\mathcal{U}(0.75, 1.5)$ \\
Context block & scale $\mathcal{U}(0.90, 1.00)$, aspect ratio $\mathcal{U}(0.75, 1.5)$, target patches removed \\
Appearance loss & $\ell_2$ between predicted and target-encoder patch embeddings \\
Optimiser & AdamW, $\beta=(0.9, 0.999)$, weight decay 0.05 (constant), no gradient clipping \\
Learning rate & cosine decay to $10^{-6}$ \\
\midrule
\multicolumn{2}{@{}l}{\emph{Structural Anchoring}} \\
Gabor bank & $O=8$ orientations ($\alpha_o = o\pi/8$), $S=3$ scales; (kernel size, $\sigma_s$, $\kappa_s$) = (5, 1.5, 3), (9, 3.0, 6), (13, 4.5, 9) px; aspect ratio $\gamma=0.5$, phase 0; zero mean, unit $\ell_2$ norm \\
Descriptor & $C=3$ (per RGB channel); size $D_g=C\times O \times S=72$ \\
Structure predictor & separate from the appearance predictor: same architecture (width 128, depth 6, 2 heads), own mask token and output projection $128{\to}256$ + LayerNorm \\
Structure loss & InfoNCE, temperature $\tau=0.1$, over all target patches of the batch ($N_b\le4096$) \\
Loss weight $\omega$ (Eq.~7) & 0.3, constant \\
\midrule
\multicolumn{2}{@{}l}{\emph{Synthetic Domain Perturbation}} \\
Applied to & context-encoder input only \\
Probability, strength & $p=0.5$ per image; $\sigma=0.6$ (Section~\ref{sec:domain_shift}) \\
Operators & All (Table~\ref{tab:corruption_ops}) \\
\midrule
Extra trainable params & 1.30\,M (structure predictor 1.26\,M, head 42\,k; pre-training only) \\
Extra inference cost & none \\
\bottomrule
\end{tabularx}
\end{table}

\subsection{Evaluation protocols}
\label{sec:impl_eval}

We evaluated the methods under two kinds of shift. \emph{Cross-domain} evaluation asks whether features learned
in some capture conditions (domains) of one dataset transfer to other conditions and to new identities. \emph{Cross-dataset}
evaluation asks whether features pre-trained on one or more datasets transfer to a different dataset
(other sensors, protocols and subjects), without adaptation (zero-shot) and with a light linear adapter.

\paragraph{Gallery and probe.} Every evaluation set (test set) is split per identity in all experiments: a $20\%$ fraction of each identity's images (at least one) forms the gallery and the rest creates the probe set.

\paragraph{Cross-domain.} The identities of the dataset are split at random into 80\% training and 20\% held-out identities. Pre-training uses the images of the training identities in the training domains. Three settings isolate the sources of shift: \emph{Seen-Domain Unseen-ID} uses the held-out identities in the training domains (new identities); \emph{Unseen-Domain Seen-ID} uses the training identities in the other domains (new domains); \emph{Unseen-Domain Unseen-ID} uses the held-out identities in the other domains (both). In XJTU-UP, a domain is a device and lighting pair (iPhone or Huawei; natural light or flash), and an identity is one hand. We train either on a single domain (one device under one lighting condition) or on all images of one device (natural light and flash), and test on the remaining domains. In X-Palm, we use two splits. In the variation split, we train on S1 (separated fingers, close, joint fingers, flash light, bent fingers, random) and test on the other variations (roll, text, pitch, far, wet). In the device split, we train on training device or devices (e.g., iPhone) and test on the rest.

\paragraph{Cross-dataset.} Pre-training uses all images of the training datasets and the model is evaluated without any further training on the unseen dataset, which uses all of its images to create gallery and probe sets. The \emph{seen datasets} columns split the labelled pre-training images themselves into gallery and probe, so they measure how well the training identities are separated, not generalisation.

\paragraph{Linear adapter.} The adapter measures how well the frozen features transfer when a small amount of labelled data of the target dataset is available. The encoder is never updated; the adapter is a linear projection $W$ ($256{\to}256$, no bias, initialised to the identity) on the frozen, $\ell_2$-normalised 256-d embedding $f$, trained with a linear identity classifier on top (one output per adaptation identity, discarded after training) and the softmax cross-entropy loss. We use AdamW with learning rate $3{\times}10^{-3}$ and weight decay $10^{-4}$, batch size 64 and 300 epochs; at test time the embedding is $\ell_2$-normalised $Wf$. The adaptation data are 20\% of the target dataset, in one of two splits. With \emph{held-out IDs}, 20\% of the identities train the adapter and the gallery and probe come from the remaining identities. With \emph{enrolled IDs}, 20\% of images of each identity $i$ (leaving at least two samples) train the adapter and the remaining images of the same identities form the gallery and probe.

\end{document}